\documentclass[]{fairmeta}
\title{Moodist:\texorpdfstring{\\}{ }GPU Collectives as CPU-Driven Compiled Plans}

\author[1]{Vegard Mella}
\author[2]{Thu Ngoc Le}
\author[1]{Jacob Kahn}

\affiliation[1]{FAIR at Meta Superintelligence Labs}
\affiliation[2]{Columbia University}

\abstract{
Modern deep learning workloads in large-scale pre-training and reinforcement learning (RL) are sharded over large GPU clusters with high-performance network fabrics. Communication remains a significant contributor to overall training overhead even with considerable attention paid to optimizing both software and hardware. High-performance computing (HPC) primitives for data transfer between accelerators are typically provided by collective communications libraries, which implement an established set of operations. We introduce \moodist, a collective communications library that competes with and often outperforms leading libraries for NVIDIA GPUs. \moodist uses zero-copy, CPU-driven orchestration, rail-aligned hierarchical collectives, compiled plans with on-the-fly kernel generation, and a lightweight runtime that can plan and execute communication via efficient coroutines. On GB300, \moodist achieves geometric-mean speedups of 1.44--1.98x over NCCL's fastest mode per configuration, up to 4.98x, and transfers a 671B-parameter model in 0.5 s, 32x faster than PyTorch DTensor. \moodist is open source and available for use at \url{https://github.com/facebookresearch/moodist}.
}

\date{\today}
\correspondence{Vegard Mella at \email{vegardmella@meta.com}}

\metadata[Code]{\url{https://github.com/facebookresearch/moodist}}
\usepackage{enumitem}
\usepackage{xspace}
\usepackage{float}
\newcommand{\moodist}{\texttt{moodist}\xspace}
\newcommand{\compileop}{\texttt{compile\_op}\xspace}

\begin{document}

\maketitle

\section{Introduction}
\label{section:intro}

Modern approaches for scaling neural models involve sharding and distributing computation across very large clusters of hardware accelerators including GPUs, TPUs \citep{Jouppi_2017}, and with increasingly high-bandwidth, low-latency network fabrics. In addition to scaling recipes such as neural pre-training \citep{devlin-etal-2019-bert,NEURIPS2020_1457c0d6} and studying scaling laws therein \citep{kaplan2020scalinglawsneurallanguage,NEURIPS2022_c1e2faff}, reinforcement learning (RL)-based post-training algorithms, introduced later in training pipelines, are standard in today's state-of-the-art models. These factors, along with the increasing scale of GPU clusters, accelerators, and network fabrics as a whole, significantly increase the complexity of communication algorithms and infrastructure for large-scale deep learning workloads.

Modern accelerators and network fabrics typically use Remote Direct Memory Access (RDMA) \citep{rfc5040} to exchange data directly between accelerators without involving host CPUs, which avoids indirection, improves performance, and facilitates network fabric optimizations \citep{Guo_2016,Zhu_2015}. RDMA is exposed through host-side verbs APIs\footnote{\href{https://github.com/linux-rdma/rdma-core}{rdma-core}} and through device-side programming APIs\footnote{\href{https://developer.nvidia.com/nvshmem}{NVIDIA NVSHMEM}} with primitives that can be called from inside kernels. Deep learning workloads, like other HPC workloads, use collective communication primitives to express data movement \citep{mpi50}.

Despite optimizations to kernels that perform RDMA including communication-computation overlap or task-parallel RDMA I/O with other accelerator computation, collective performance is ultimately determined more by transport behavior --- how bits flow through a network fabric between devices --- than by kernel efficiency \citep{Gangidi_2024,318505}. In particular, GPU-driven libraries for communication often tie network bandwidth to GPU resources such as CTAs and staging buffers, with handshakes per buffer slot in transfers \citep{Hu_2025}. Zero-copy approaches for collective communication are efficient \citep{si2026collectivecommunication100kgpus}, but they require registration or symmetric memory, and only cover some algorithmic paths. Further, topology-aware data movement is hand-built per collective in today's frameworks, and resharding for model weight transfer typically falls back to AllGather primitives with slicing \citep{kandadi2026ncclm2nlayouttopologyaware}.

To implement these improvements and optimizations at scale, we introduce \moodist, an efficient collective communications library. \moodist is designed with the following architectural principles:
\begin{enumerate}
\item \textbf{CPU-orchestrated execution}. \moodist moves collective management off of the GPU. Each process group runs a single CPU thread that executes the network part of each collective as a simple coroutine, which can make on-the-fly determinations about how best to move data; operations within an NVLink domain run entirely in a generated kernel.
\item \textbf{Zero-copy, engine-scheduled data transfer.} Rather than staging data through intermediate buffers, \moodist moves chunks directly between user buffers allocated by \moodist with one-sided RDMA, and its CPU engine schedules transfers to avoid hot spots, keeping transport control at the collective layer, where scheduling is known.
\item \textbf{Rail-aligned hierarchical communication.} A step beyond rail-awareness in network fabric, \moodist organizes collectives to minimize the number of inter-node communication steps, forwarding data over NVLink within an NVLink domain rather than across the network where possible. Data crosses the network once per domain and fans out over NVLink, while reductions combine within a domain and share one partial result per domain.
\item \textbf{Compiled communication plans.} \moodist takes the ranks, regions, and shardings of source and destination tensors and compiles them into a complete runnable closure, including autotuned GPU kernels, at runtime.
\item \textbf{RoCE discovery and deployability.} \moodist discovers fabric topology and rail structure empirically via reference probes rather than relying on annotations and heuristics, and staggers connection bring-up with randomized backoff. It also features a PyTorch-independent C ABI core.
\end{enumerate}

We show that the combination of these contributions results in a lightweight framework for collective communications and matches and often exceeds the performance of competitor libraries such as NCCL, as benchmarked in \Cref{sec:performance}. \moodist loads its CUDA dependencies (the driver API and NVML) dynamically rather than linking against the CUDA runtime, statically links its RDMA user-space libraries, is implemented with an emphasis on reliability and debuggability, and has particularly strong peer-to-peer transfer performance, which is important for RL workloads. The largest gains are for small and medium message sizes across collectives, and for AllReduce across NVLink domains. \moodist achieves parity with other optimized frameworks for large AllGather and ReduceScatter operations, but performs model transfers up to 32x faster than PyTorch DTensor.

\section{Background and Related Work}
\label{sec:background_related_work}

As neural architectures have increased in size from early precursors \citep{NIPS2012_c399862d} to models with hundreds of millions or billions of parameters \citep{devlin-etal-2019-bert,NEURIPS2020_1457c0d6}, the amount of memory required to train them has increased dramatically. As such, techniques towards sharding across a variety of modeling dimensions have been introduced \citep{shoeybi2020megatronlmtrainingmultibillionparameter,Rajbhandari_2020,Zhao_2023}, along with numerous libraries \citep{NEURIPS2019_bdbca288,Li_2020} that implement these schemes with collective communication primitives\footnote{E.g., \href{https://github.com/NVIDIA/nccl}{NVIDIA NCCL}, \href{https://github.com/ROCm/rccl}{AMD RCCL}}.

As the scale of both models and training has increased, and as accelerators' arithmetic throughput has increased alongside advances in hardware, the amount of exposed, or unoverlapped, communication in large-scale training has increased commensurately \citep{fernandez2025hardwarescalingtrendsdiminishing}.

\subsection{Network Fabrics}
\label{sec:network_fabrics}

As accelerators have progressed, network fabrics have become increasingly sophisticated to handle bandwidth and latency requirements at increasing scale. While early datacenter accelerators (e.g., NVIDIA Fermi\footnote{\href{https://www.nvidia.com/content/PDF/fermi_white_papers/NVIDIA_Fermi_Compute_Architecture_Whitepaper.pdf}{NVIDIA Fermi architecture}}) staged inter-node communication through host memory and CPUs, NVIDIA's Kepler-generation datacenter GPUs\footnote{\href{https://www.nvidia.com/content/dam/en-zz/Solutions/Data-Center/tesla-product-literature/NVIDIA-Kepler-GK110-GK210-Architecture-Whitepaper.pdf}{NVIDIA Kepler architecture}} introduced remote direct memory access (RDMA) via GPUDirect RDMA\footnote{\href{https://docs.nvidia.com/cuda/gpudirect-rdma/index.html}{NVIDIA GPUDirect RDMA}}, allowing GPUs to communicate directly from accelerator to accelerator. Still, it took significant time for new network protocols to support such communication. InfiniBand\footnote{\href{https://www.infinibandta.org/ibta-specification/}{InfiniBand Trade Association specification}} fabrics supported NVIDIA's Volta microarchitecture and V100 GPU RDMA at larger scale \citep{Vazhkudai_2018}, and comparable direct paths have since appeared for other accelerators, such as TPUDirect\footnote{\href{https://cloud.google.com/blog/products/compute/tpu-8t-and-tpu-8i-technical-deep-dive}{Google Cloud TPUDirect (TPU 8t)}} for Google TPUs.

Given that InfiniBand clusters can accommodate at most about 48,000 endpoints per subnet in common configurations, increasing fabric size, along with the introduction of new first-party RDMA fabrics built on other protocols, introduced alternatives. RDMA over Converged Ethernet (RoCE) emerged as a foundational technology, powering commercial and first-party fabrics such as Spectrum-X\footnote{\href{https://www.nvidia.com/en-us/networking/spectrumx/}{NVIDIA Spectrum-X}}, with still others customizing fabrics on top of RoCE foundations; cloud providers have also built alternative Ethernet-based RDMA transports, such as the Scalable Reliable Datagram (SRD) protocol underlying AWS EFA \citep{Shalev_2020}. Ethernet technologies such as RoCE scale to a larger set of network topologies, and are widely used today.

Over time, additional developments in datacenter networking have also improved fabric scale and performance. Fixes for priority flow control (PFC) failures at scale, such as deadlocks and pause-frame storms \citep{Guo_2016}, and improved congestion control algorithms \citep{Zhu_2015,Mittal_2018} have made feasible large-scale training on RoCE fabrics \citep{Gangidi_2024,grattafiori2024llama3herdmodels,Qian_2024,295549}. Rail-optimized and rail-only topologies \citep{Wang_2024} along with larger NVLink domains such as NVL72\footnote{\href{https://www.nvidia.com/en-us/data-center/gb300-nvl72/}{NVIDIA GB300 NVL72}} further change the number of local domain-eligible devices for data movement, and new transfer protocols \citep{hoefler2025ultraethernetsdesignprinciples,sohan2026multipathreliableconnectionmrc,318505} improve performance across large fabrics.

\subsection{Collective Communications Libraries}
\label{sec:cc_libraries}

Collective communications libraries for high-performance GPU fabrics are often defined in terms of collectives from the Message Passing Interface (MPI) \citep{mpi50}. For GPU-based settings, NCCL is the de facto library for communication, and is built on connection channels, CTAs, and a CPU proxy \citep{Hu_2025}, as discussed further in \Cref{sec:design}. NCCL implements PAT for AllGather/ReduceScatter at large scale \citep{jeaugey2025patnewalgorithmallgather}, and features GPU-initiated networking \citep{hamidouche2025gpuinitiatednetworkingnccl} and recently added zero-copy and zero-SM features.

Alternative designs to NCCL have recently been proposed, such as NCCLX/CTran, host-driven networking libraries that have been tested at 100k-GPU scale \citep{si2026collectivecommunication100kgpus}. Other libraries are host-compiled, such as HCCL, built for Meta's MTIA accelerator \citep{bland2026hcclcollectivecommunicationmeta}. In UCX/UCC \citep{Shamis_2015,Venkata_2024}, CPU progress engines drive communication. Still other frameworks enable programmable GPU-driven primitives, such as MSCCL++ \citep{Hwang_2026}; or scheduling flexibility such as in T3 \citep{Pati_2024}, which can enable more programmable communication-computation overlap.

Beyond standard collectives, and increasingly in service of new architectures, expert-parallel dispatch and combine algorithms have been implemented in standalone frameworks such as DeepEP\footnote{\href{https://github.com/deepseek-ai/DeepEP}{DeepEP}} and UCCL-EP \citep{mao2026ucclepportableexpertparallelcommunication}. For RL-based workloads where efficient model transfer is important, dedicated transfer engines have been built for RL weight updates and disaggregated inference \citep{305212,licker2026fabriclibrdmapointtopointcommunication}. NCCL M2N \citep{kandadi2026ncclm2nlayouttopologyaware} and others have implemented resharding as collectives, similarly to how \moodist implements collectives and arbitrary region maps (via \compileop) in a single, CPU-driven RDMA library.

\section{Design Overview}
\label{sec:design}

Recent improvements to collective communications libraries optimize how Cooperative Thread Arrays (CTAs)\footnote{\href{https://docs.nvidia.com/cuda/parallel-thread-execution/index.html}{NVIDIA PTX ISA}} perform work needed for communication --- these include reductions, indexing operations, and copies into efficient formats for RDMA transfer. CTAs are the PTX counterpart of CUDA's thread block model \citep{Nickolls_2008}. These frameworks typically define communication channel abstractions that can be used to logically send data.

Several well-established collective communications frameworks are widely used across accelerators. In NVIDIA's ecosystem, NCCL is a widely used, open-source collective communications library that powers numerous NVIDIA GPU communication workloads across GPU generations.

\begin{figure*}[t]
     \centering
     \includegraphics[width=\textwidth]{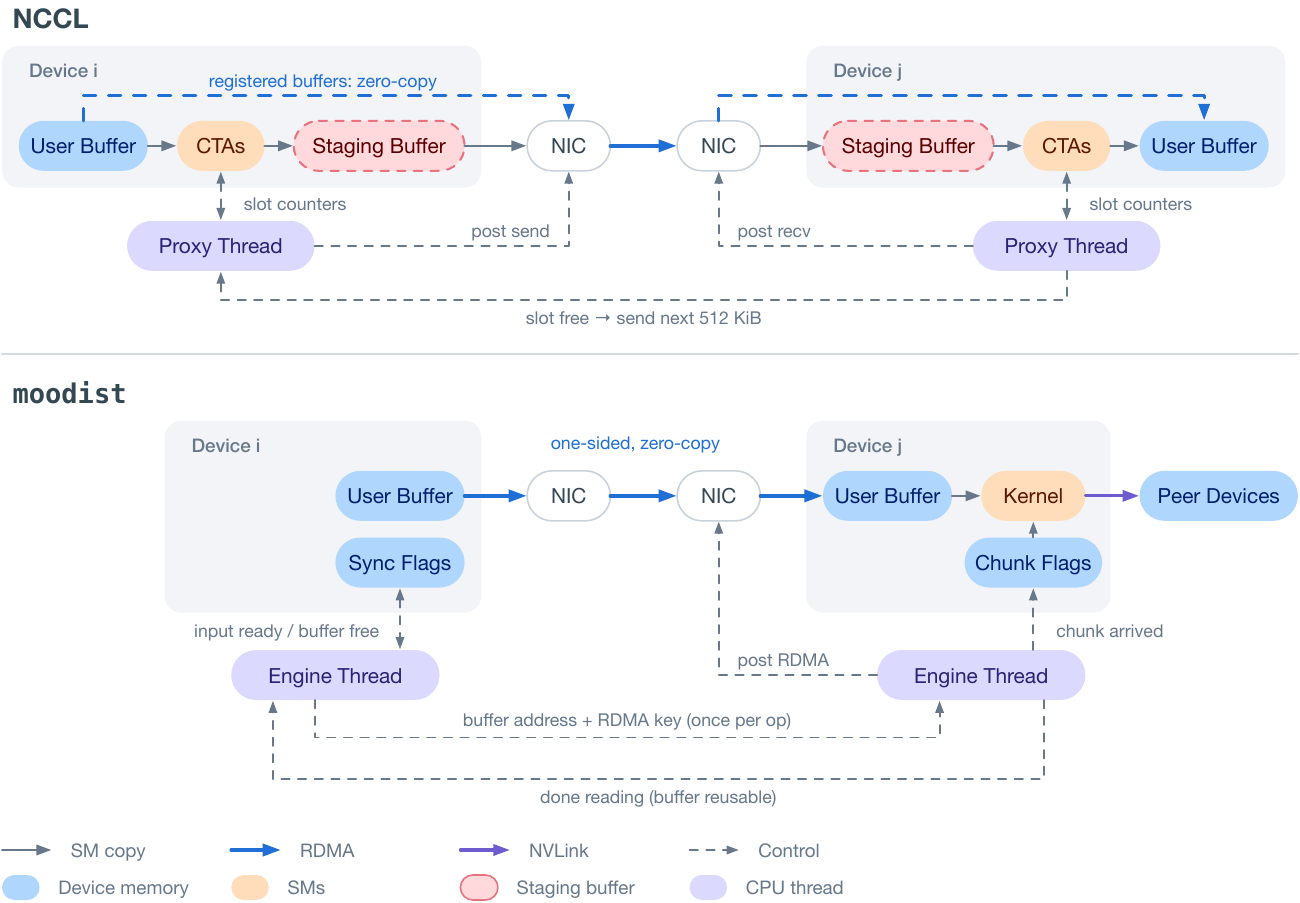}
     \caption{The architecture of \moodist and NCCL libraries, describing a copy transfer between two devices on different nodes. In NCCL (top), CTAs copy the user buffer into staging slots, and a proxy thread sends the data in each slot. The receiving device sends a signal to the sender for each slot indicating readiness to receive that slot's data, after which CTAs copy data out into the destination device's buffer. In \moodist (bottom), addresses and keys are exchanged once per operation. NICs read directly from the source user buffer into the destination buffer, with one signal flag per chunk. No staging buffer or CTA computation is required on the RDMA path.}
     \label{fig:anatomy}
\end{figure*}

NCCL is designed around several key decisions \citep{Hu_2025}:
\begin{enumerate}
\item \textbf{One communication channel corresponds to one CTA}. There is a 64-channel limit; on Blackwell GPUs, NCCL uses at most 16 CTAs by default as of NCCL 2.28.3\footnote{\href{https://docs.nvidia.com/deeplearning/nccl/release-notes/rel_2-28-3.html}{NCCL 2.28.3 release notes}}.
\item A \textbf{simple protocol} defines a 4 MiB buffer per connection per channel with 8 distinct slots.
\item A specific \textbf{network design path}, as illustrated in \Cref{fig:anatomy}. Starting with a User Buffer:
    \begin{enumerate}[label=\alph*)]
    \item Per-channel CTAs copy into a staging buffer.
    \item A CPU proxy thread sends each filled slot to the destination.
    \item The receiving device sends clearance bits per 512 KiB slot to the sender.
    \item Destination device CTAs copy data out of the destination staging buffer.
    \end{enumerate}
\item \textbf{Increasing bandwidth requires adding channels}: bus bandwidth grows with the number of channels. In particular, as the number of channels increases, more CTAs, active connections, and staging memory are all required, and are held for the duration of the transfer.
\end{enumerate}

NCCL has recently added zero-copy capabilities for communications\footnote{\href{https://docs.nvidia.com/deeplearning/nccl/user-guide/docs/usage/bufferreg.html}{NVIDIA NCCL user buffer registration}}. In this configuration, GPU NICs can use user memory directly, but only for certain collectives, and handshakes between each slot (requiring their corresponding active CTAs) are still required. Ring ReduceScatter, in-place AllReduce, and PXN (PCI $\times$ NVLink) don't currently use zero-copy. Symmetric memory\footnote{\href{https://docs.nvidia.com/deeplearning/nccl/release-notes/rel_2-27-3.html}{NCCL 2.27.3 release notes}} features add zero-copy kernels within NVLink domains, but these kernels still require active CTAs. While zero-SM AllGather and AllToAll are available in NCCL, they remain opt-in, are path-dependent, and do not support reductions\footnote{\href{https://docs.nvidia.com/deeplearning/nccl/release-notes/rel_2-30-7.html}{NCCL 2.30.7 release notes}}.

\moodist inverts many of these design decisions. Each collective is compiled into a plan, as further described in \Cref{sec:compileop}. Network I/O is orchestrated by a CPU thread. RDMA occurs in a read-driven fashion; addresses are only exchanged once per operation, along with one signal flag per chunk. NVLink components are executed by a small generated kernel which runs copies, reductions and NVLS\footnote{\href{https://www.nvidia.com/en-us/data-center/nvlink/}{NVIDIA NVLink SHARP (NVLS)}} multicast operations. As opposed to NCCL, \moodist is zero-copy by default for data movement between user tensors in all primitives, as shown in the bottom of \Cref{fig:anatomy}, for tensors/buffers allocated from \moodist's allocator or communication pool. PyTorch-allocated tensors are copied through pool buffers; the performance cost of this copy is illustrated in \Cref{tab:latency_modes}.

\subsection{Execution model}
\label{sec:execution_model}

\paragraph{CPU Engine} \moodist features an engine with a dedicated thread per process group. Each thread is pinned to the GPU's NUMA node. All in-flight operations with RDMA work are executed as lightweight coroutines on this thread; operations within a single NVLink domain are launched directly as a generated kernel from the calling thread, without involving the CPU engine. A fixed concurrency limit of 16 slots per process group constrains how many operations can run simultaneously; in addition to CUDA streams, \moodist abstracts its own concurrency slots per thread. CPU engine threads sleep when idle and busy-poll when active. Operations only become active when they are at the front of both the stream and slot's queue. The per-stream order determines operation order, but different streams and slots can interleave concurrently.

\paragraph{Stream Integration} All collective operations in \moodist run on the caller's current stream rather than an internal communication stream. Each operation's handshake with its stream has four steps:
\begin{enumerate}
\item A stream writes a \texttt{ready} flag with a memory operation on that stream before launching a kernel.
\item The CPU engine publishes buffer addresses and RDMA keys to peers involved in the operation.
\item The CPU engine writes per-chunk completion flags directly into GPU memory on the destination device when data transfers are complete; the destination device waits on those signal flags.
\item An exit handshake guarantees peers are finished reading before the stream moves to the next operation. This allows buffer re-use, even in \moodist's zero-copy regime.
\end{enumerate}
If an operation has no NVLink work (e.g., with one GPU per node), no kernel is launched, and the stream only waits on the flags. Conversely, an operation with no RDMA work (e.g., within one NVLink domain) skips this handshake entirely.

\paragraph{Ordering and Robustness} \moodist includes small implementation details to prevent breakage. Each collective operation carries an ID with it; mismatched collectives across ranks fail quickly with straightforward diagnostics, rather than hanging. If operations don't execute successfully, errors are raised on every rank for improved visibility. Finally, in a similar fashion to PyTorch, process groups can time out to avoid indefinite blockage in the event of hardware failure.

\paragraph{Prior Work} Several of the above execution attributes are notable in contrast to NCCL and other collectives implementations. First, \moodist autotunes between 4 and 16 CTAs for copies, and between 8 and 32 CTAs for reduction operations, whereas NCCL ties one CTA to each communication channel, including for network transfers. CTran executes host algorithms on a background CPU thread while executing a stall kernel on the relevant stream, whereas \moodist implements stream memory operations and NVLink-only kernels. In UCC, CUDA execution contexts operate in driver mode using \texttt{cuStreamBatchMemOp} for kernel-free stream integration. Other approaches such as GPUDirect Async \citep{Agostini_2018} enable stream-triggered communication. Still other designs such as VCCL \citep{zhang2026efficientreliableobservablecollective} feature SM-free peer-to-peer transfers via a CPU proxy and copy engines with write and wait values on streams; HOCCL \citep{fei2026hoccloffloadingcollectivecommunication} also enables memory operations on streams without SMs via staging buffers, but does not support reductions. ConCCL \citep{Agrawal_2025} uses CPU-orchestrated DMA-engine collectives to move data. Finally, recent versions of NCCL feature hierarchical zero-SM collectives. \moodist instead uses small kernels for NVLink transfers. Copy engines can run concurrently with GPU-side copies where possible (e.g., symmetric memory transfers), but copies from other devices over NVLink run serially, and many small copy launches introduce additional overhead.

\subsection{Data Path and Transfer Scheduling}
\label{sec:data_path}

Data is transferred in \moodist using zero-copy memory. Tensors are registered once per allocation either from \moodist's CUDA device allocator, or from a communication pool, which allocates buffers at the same offset on every rank (as is required for NVLS). If allocated directly from wrapping frameworks such as PyTorch, buffers are copied through pool buffers; \Cref{sec:collectives} evaluates the cost of this copy. Process-group collectives accept any tensor, copying where needed, while direct use of \compileop requires tensors in \moodist memory.

\moodist is read-driven, and all reads are one-sided. The destination device's CPU engine reads straight into the output buffer. Data is transferred in 128 KiB pieces; 8 pieces can be moved per RDMA device concurrently, for up to 4 devices (e.g., one NIC port per rail). Smaller transfers can be split across devices. Reads are ordered so that each source buffer has about one reader at a time, given that several reads over a single NIC link increase congestion. If transfer sizes are unequal across devices, we find that it is best to read from multiple sources at once to distribute I/O load.

The choice of reads rather than writes is primarily motivated by the tendency for ranks to drift out of step --- if two unsynchronized writers are senders for the same receiver, fabric congestion control empirically slows down transfer for both writing devices. RDMA writes remain available as an option, and help some mid-size reductions.

When the NIC guarantees ordering, a chunk's signal is written immediately after its data. If ordering cannot be guaranteed, a flush read is executed first at a small cost (typically about 5~$\mu$s). On RoCE fabrics with NVIDIA ConnectX\footnote{\href{https://www.nvidia.com/en-us/networking/ethernet-adapters/}{NVIDIA ConnectX}}, Data Direct is used if supported, similarly to NCCL.

\paragraph{Prior Work} CTran implements write-striping. MRC \citep{sohan2026multipathreliableconnectionmrc} implements \texttt{WRITE/WRITE\_IMM} rather than using RDMA \texttt{READ}; Ultra Ethernet \citep{hoefler2025ultraethernetsdesignprinciples} uses receiver credits to schedule. NCCL implements clear-to-send flags per transfer slot even when buffers are registered. \moodist keeps scheduling at the collective layer, where the whole transfer pattern is known.

\subsection{Compiled Communication Plans}
\label{sec:compileop}

\moodist features a small, just-in-time compiler for compiling reusable operations that run in stream order given parameterized collectives --- the compiler is invoked via \compileop. The interface is parameterized as follows: \compileop\texttt{(group, dtype, inputs, outputs, reduce)}, where inputs and outputs are per-rank regions, and offsets and shapes are to be given in a global index space for the buffer. Supported reductions (if enabled) include \texttt{sum}, \texttt{avg}, \texttt{min}, and \texttt{max}. If \texttt{any} is specified instead, overlapping regions are copied from a single source rather than reduced. If interoperating with PyTorch, \moodist builds the region specifications from \texttt{DTensor} placements, which the compiler then plans. Calling the compiled operation with tensors returns a future ordered in the operation's stream.

Compilation follows the procedure below, runs once per shape, and covers all ranks together:
\begin{enumerate}
\item Operation and buffer specifications are exchanged across ranks by the CPU engine.
\item The compiler computes buffer intersect regions: the ranges of global tensor indices where one rank's input region overlaps another rank's output region, i.e., the data the first rank must send to the second.
\item Outputs are divided into cells on the grid of region boundaries, with one buffer source per cell (or every source in the case of a reduction).
\item The compiler resolves cell offsets at both ends of the transfer, and outputs transfer objects.
\item Transfers between NVLink-reachable GPUs (on the same node, or in a multi-node NVLink domain such as an NVL72 rack) are written into a kernel; remaining transfers are expressed as RDMA reads.
\item Data distributed across multiple GPUs in a domain is planned to route through proxies --- see \Cref{sec:communication_algorithms}.
\item Reductions are divided into one piece per destination. Given a reduced cell needed by $m$ destination ranks, the cell is split into $m$ byte ranges, so that each destination device $d$ reads its corresponding range from every source, combines it, and stores the result to all $m$ destinations. \Cref{sec:communication_algorithms} describes one-pass, fused ReduceScatter and AllGather with this approach.
\end{enumerate}

\begin{figure*}[t]
     \centering
     \includegraphics[width=0.75\textwidth]{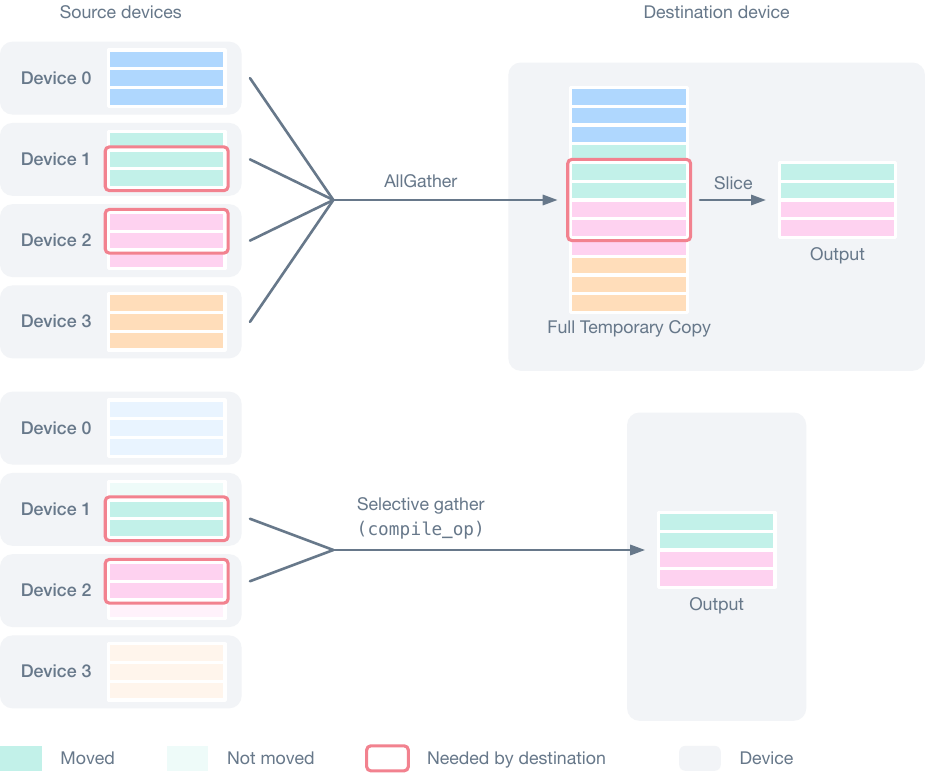}
     \caption{\compileop with a gather operation on a tensor. In this case, the destination device only needs some chunks of the source tensor, which is sharded across source devices. AllGather (top) pulls all sharded buffers into a full temporary copy before a local slice indexes needed chunks. \compileop (bottom) enables building a selective, indexed gather operation, which moves only the needed chunks from the required source devices, and writes the output in place at offsets precomputed at compile time, for any tensor shape and device count.}
     \label{fig:compileop}
\end{figure*}

Compilation errors in gaps, overlapping data, or alignment are surfaced on every rank, and halt execution. Only base buffer addresses are exchanged across CPU hosts; kernels contain pre-computed offsets for each buffer. As such, the indexing into the receiver's data layout occurs as part of the transfer, and the destination device only gets its respective chunks, written in-place. \Cref{fig:compileop} illustrates an example with AllGather, where only the needed chunks are written in-place, rather than slices through full temporary gathered copies of the distributed source buffers.

Kernels themselves are generated using a typed builder that emits PTX directly; the driver JIT-compiles the resulting kernel. Copies use TMA\footnote{\href{https://docs.nvidia.com/cuda/hopper-tuning-guide/index.html}{NVIDIA Tensor Memory Accelerator (TMA)}} where possible. Loads occur in bulks of 32 KiB shared memory writes, and one bulk store occurs per destination. Transfers via NVLS use multicast load and store primitives. After compilation, transfers (offsets, sizes, and destinations) are stored in tables that the kernel reads --- the generated code doesn't grow with the number of transfers.

\paragraph{Autotuning} \compileop also tunes the kernel launch across parallelism dimensions. Copies can use $\{4, 8, 12, 16\}$ blocks by 128 threads; reductions can use $\{8, 16, 24, 32\}$ blocks by 256 threads. Each candidate configuration is timed for performance --- ranks defer to the setting that is best for the slowest rank, once, at kernel compile time.

\paragraph{Limitations} \compileop is in active development, and several limitations inform future work. Importantly, buffer chunks must be contiguous at both ends to be eligible for transfer via compiled kernel. If buffers are not fully contiguous, strided components flow through a temporary buffer in addition to a copy. TMA tensor maps, which can mitigate some of these challenges, remain future work to be added. Further, data always moves in 16-byte units, and is not configurable. In general, compile time is well amortized, but recompilations must occur for new shapes before caching, and new kernels typically require 1--2 seconds to compile on their first call, with large plans taking longer (\Cref{tab:compileop}).

\paragraph{Prior Work} Other frameworks reshard tensors or synthesize communication schedules, including NCCL M2N, which is capable of resharding between layouts, but only 1D or 2D meshes that have a single sharded axis, and without any autotuning. MSCCLang \citep{Cowan_2023} and MSCCL++ are also capable of generating ahead-of-time schedules for standard collectives with shape and collective details specified up-front. Other types of schedule synthesis can derive schedules for fixed collectives for a given pre-specified topology, including SCCL \citep{Cai_2021}, TACCL \citep{285084}, TE-CCL \citep{Liu_2024}, and ForestColl \citep{316760}. ParallelKittens \citep{sul2025parallelkittenssystematicpracticalsimplification} enables TMA copies between GPUs inside kernels. PyTorch DTensor's \texttt{redistribute}\footnote{\href{https://docs.pytorch.org/docs/stable/distributed.tensor.html}{PyTorch DTensor (\texttt{torch.distributed.tensor})}} is capable of running all-to-all primitives for 1D reshards and AllGather over chunks for strided shards, but only changes tensor placements within a DeviceMesh. Moving tensors across meshes (e.g., training to inference ranks) requires a full tensor and a broadcast operation; see \Cref{tab:compileop}. \compileop can compile any device region between any sets of ranked devices, over NVLink and RDMA, as a single operation.

\subsection{Collectives as Compiled Plans}
\label{sec:communication_algorithms}

Compilation of a collective and its respective parameters produces a cached \compileop specification per shape. These map rows or columns of a buffer (or the whole buffer) for input and output devices. Given this specification, \moodist performs additional passes to assess fabric proxies, domains, cross-domain communication, and more.

For data needed outside of an NVLink domain, a proxy pass locates data on a corresponding domain, then uses communication via GPUs on the matching rail. The data flow thus uses the GPU with the same local rank (and rail) as the source to read the data, before fanning out via NVLink to the destination devices in its domain. Pipelining is enabled as part of a compiled plan across the rail $\rightarrow$ NVLink transfers for chunks of 4 MiB or larger.

For reductions within a domain, ReduceScatter and AllGather operations can be fused into a single pass; NVLS is enabled for AllReduce operations from 8 GPUs (12 in the case of a single destination GPU) and consumes few SMs. Reductions across domains operate by computing a partial result inside each domain. GPUs on the same rail then read the other domains' partial results over RDMA through scratch buffers (with 2 MiB transfer slots and using credits for read availability). In this configuration, for a tensor of size $S$ across $k$ domains of $n$ GPUs, network traffic per GPU is $S \cdot \frac{k - 1}{n}$, or $S \cdot \frac{2 (k - 1)}{kn}$ in two rounds. A simple heuristic cost model decides whether or not one or two rounds is optimal. For large ReduceScatters, a ring algorithm across domains is used. One- and two-round plans give bit-identical results, while the ring of domains and NVLS can round differently.

\paragraph{Prior Work} NCCL implements ring and tree algorithms (tree for AllReduce only) and uses heuristics to decide the optimal choice. PAT provides log-step AllGather and ReduceScatter at scale (in NCCL, with one GPU per node), and NVLS-Tree\footnote{\href{https://docs.nvidia.com/deeplearning/nccl/release-notes/rel_2-18-1.html}{NCCL 2.18.1 release notes (NVLink SHARP + Tree)}} combines NVLink SHARP within domains with a tree across them. Swing \citep{295653} short-cuts rings for efficient AllReduce using similar ideas, and \citet{Chen_2026} implements hierarchical multi-rail ReduceScatter/AllGather for MPI. Blink \citep{wang2019blinkfastgenericcollectives} and TCCL \citep{Kim_2024} both feature topology discovery ahead-of-time. \moodist, in contrast, determines a hierarchy view during the compilation of a collective plan --- nothing is hand-specified per collective. Large Broadcast/Reduce primitives are not yet optimized and are root-bound: the root sends the whole tensor to (Broadcast) or receives it from (Reduce) every other rank. Neither is performance-critical in important workloads, which rely on AllGather, ReduceScatter, and AllToAll \citep{Rajbhandari_2020,Zhao_2023,mao2026ucclepportableexpertparallelcommunication}; Broadcast is mostly used for one-time weight distribution.

\subsection{Implementation and Deployability}
\label{sec:implementation}

\moodist is written with a C ABI core with no dependency on PyTorch. Interoperability with PyTorch is implemented with thin wrappers per PyTorch version. The CUDA driver and NVML are loaded at runtime, and the driver API JIT-compiles PTX. \texttt{rdma-core} is included as a statically linked dependency at library build time.

Modern deep learning workloads are executed across many different cluster environments, and given this, framework topology awareness is critical to adapt kernels, primitives, and workloads. \moodist can discover topology, including rails, via RDMA probes; the result is cached per process. Rail-optimized clusters are common today \citep{Gangidi_2024,Wang_2024}, as are predictable NVLink domain configurations, e.g., NVIDIA GB300 NVL72, which places 72 GPUs in one NVLink domain per rack.

Further, at very large sizes, fixed costs of connections at startup can become pain points for debugging and preemption in cluster settings \citep{295549,si2026collectivecommunication100kgpus}. \moodist mitigates this in part by starting connections in a staggered order --- the address-resolution step of a connection is retried with randomized exponential backoff when it times out.

\section{Evaluation}
\label{sec:performance}

\subsection{Methodology}
\label{sec:methodology}

In the sections that follow, we discuss the performance of \moodist empirically. We benchmark \moodist on NVIDIA GB300 hardware with NVL72 on a RoCE fabric via NVIDIA Spectrum-X. We find that cluster shape (NVLink domains $\times$ GPUs per domain, \Cref{tab:setups}) creates more variance in results than does GPU count given consistent scaling behavior, per \Cref{tab:speedup}. Single-rack benchmarks are NVLink only, multi-rack and 256 GPU benchmarks add the proxy pass and cross-domain reductions, and RoCE-only benchmarks are fabric-dominated.

\begin{table}[t]
    \centering
    \begin{NiceTabular}{lccl}
    \toprule
    Configuration & GPUs & NVLink domains $\times$ GPUs & Between domains \\
    \midrule
    One rack      & 32   & $1 \times 32$                & ---                                 \\
    Two racks     & 64   & $2 \times 32$                & Spectrum-X RoCE                     \\
    256 GPUs      & 256  & $16 \times 16$               & Spectrum-X RoCE                     \\
    RoCE only     & 32   & $8 \times 4$                 & Spectrum-X RoCE (NVLink fabric off) \\
    \bottomrule
    \end{NiceTabular}
    \caption{GB300 configurations for benchmarks with 4 GPUs per node in NVL72 rack configurations. Each GPU has one ConnectX-8 NIC at 800 Gb/s as $4 \times 200$ Gb/s RoCE ports, one per rail. Benchmarks use NCCL 2.30.7 and pre-optimized configurations based on the cluster, along with PyTorch 2.14.1 on CUDA 13.2.}
    \label{tab:setups}
\end{table}

We benchmark \moodist against NCCL 2.30.7, using PyTorch 2.14.1. All data is in \texttt{bf16} precision. Every rank is bound to its GPU's NUMA node. Medians are computed using 1000 timed iterations for $\leq 1$ MiB buffers, or 100 iterations for larger buffers. NCCL is run in three modes (plain, registered, and symmetric memory buffers), and its fastest mode is reported for each cell. \moodist configurations are all based on defaults. Timing excludes warm-up, during which each new shape compiles once (1--2 seconds). Default configurations in \moodist are fixed and are not tuned; in our experiments, tuning delivers 11--23\% improvements in some 256-GPU configurations. We measure \textit{bus bandwidth} as defined by \texttt{nccl-tests}\footnote{\href{https://github.com/NVIDIA/nccl-tests/blob/master/doc/PERFORMANCE.md}{NVIDIA nccl-tests performance documentation}}, as $2\frac{N-1}{N}\cdot\frac{S}{t}$ for AllReduce and $(N-1)\cdot\frac{S}{t}$ for AllGather and ReduceScatter, where $N$ is the number of ranks, and $S$ and $t$ are the message size per rank and the time per operation, respectively. Both libraries are called through \texttt{torch.distributed}, and each call is timed with CUDA events, whereas \texttt{nccl-tests} reports the mean over a loop of back-to-back iterations. In our benchmarks, NCCL runs with the cluster's optimized settings and with PyTorch's NCCL flight recorder (enabled by default since PyTorch 2.11\footnote{\href{https://github.com/pytorch/pytorch/blob/v2.11.0/torch/csrc/distributed/c10d/FlightRecorder.hpp\#L109-L113}{PyTorch flight recorder default (\texttt{TORCH\_FR\_BUFFER\_SIZE})}}), which captures a traceback for every collective and adds about 15~$\mu$s per call. \moodist has no online recording.

\subsection{Collectives}
\label{sec:collectives}

\begin{figure*}[t]
     \centering
     \includegraphics[width=\textwidth]{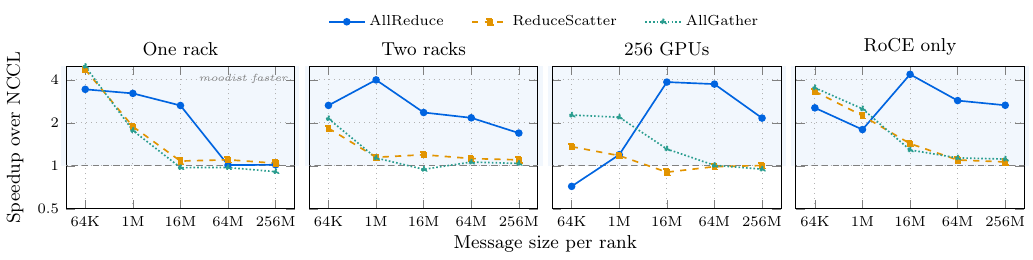}
     \caption{Speedup of \moodist over NCCL's fastest mode at each point, as in \Cref{tab:speedup}, across AllReduce, ReduceScatter, and AllGather. The shaded region of each plot is where \moodist outperforms NCCL. The message size per rank varies from 64 KiB to 256 MiB, and the y-axis is log scale. See \Cref{tab:other_collectives} for other collectives.}
     \label{fig:speedup}
\end{figure*}

\paragraph{Overview} \Cref{tab:speedup} (plotted in \Cref{fig:speedup}) demonstrates the collective performance as a speedup. For AllGather, ReduceScatter, and AllReduce collectives, \moodist outperforms NCCL by 1.69x, 1.55x, 1.44x, and 1.98x geometric mean speedups for single-rack, multi-rack, 256 GPU, and RoCE-only configurations, respectively. \moodist outperforms NCCL at small and medium sizes in particular and in AllReduce across domains. Large AllGather and ReduceScatter operations on NVL72 are at parity with NCCL.

\begin{table*}[t]
    \centering
    \begin{NiceTabular}{l*{12}{c}}
    \CodeBefore
    \rectanglecolor{metabg}{3-2}{7-4}
    \rectanglecolor{metabg}{3-8}{7-10}
    \Body
    \toprule
            & \multicolumn{3}{c}{One rack} & \multicolumn{3}{c}{Two racks} & \multicolumn{3}{c}{256 GPUs} & \multicolumn{3}{c}{RoCE only} \\
    \cmidrule(lr){2-4}\cmidrule(lr){5-7}\cmidrule(lr){8-10}\cmidrule(lr){11-13}
    Size    & AR & RS & AG & AR & RS & AG & AR & RS & AG & AR & RS & AG \\
    \midrule
    64 KiB  & 3.44\textsuperscript{s} & 4.73\textsuperscript{s} & 4.98\textsuperscript{s} & 2.65\textsuperscript{s} & 1.84\textsuperscript{s} & 2.14\textsuperscript{s} & 0.72\textsuperscript{s} & 1.36\textsuperscript{s} & 2.27\textsuperscript{s} & 2.55\textsuperscript{s} & 3.32\textsuperscript{s} & 3.52\textsuperscript{s} \\
    1 MiB   & 3.22\textsuperscript{s} & 1.89\textsuperscript{s} & 1.77\textsuperscript{s} & 4.00\textsuperscript{s} & 1.15\textsuperscript{s} & 1.14\textsuperscript{s} & 1.20\textsuperscript{a} & 1.18\textsuperscript{s} & 2.19\textsuperscript{s} & 1.80\textsuperscript{s} & 2.24\textsuperscript{a} & 2.51\textsuperscript{p} \\
    16 MiB  & 2.65\textsuperscript{s} & 1.08\textsuperscript{p} & 0.97\textsuperscript{s} & 2.37\textsuperscript{a} & 1.20\textsuperscript{s} & 0.95\textsuperscript{s} & 3.86\textsuperscript{a} & 0.90\textsuperscript{s} & 1.31\textsuperscript{s} & 4.38\textsuperscript{s} & 1.43\textsuperscript{a} & 1.29\textsuperscript{s} \\
    64 MiB  & 1.01\textsuperscript{s} & 1.10\textsuperscript{a} & 0.97\textsuperscript{a} & 2.17\textsuperscript{s} & 1.13\textsuperscript{p} & 1.06\textsuperscript{p} & 3.74\textsuperscript{p} & 0.99\textsuperscript{s} & 1.01\textsuperscript{a} & 2.87\textsuperscript{a} & 1.10\textsuperscript{a} & 1.14\textsuperscript{p} \\
    256 MiB & 1.02\textsuperscript{s} & 1.04\textsuperscript{p} & 0.91\textsuperscript{s} & 1.70\textsuperscript{s} & 1.10\textsuperscript{p} & 1.04\textsuperscript{p} & 2.16\textsuperscript{a} & 1.01\textsuperscript{p} & 0.95\textsuperscript{a} & 2.66\textsuperscript{s} & 1.07\textsuperscript{p} & 1.12\textsuperscript{a} \\
    \bottomrule
    \multicolumn{13}{l}{\footnotesize AR: AllReduce, RS: ReduceScatter, AG: AllGather.} \\
    \multicolumn{13}{l}{\footnotesize Superscript: NCCL's fastest mode (p: plain, a: registered, s: symmetric memory).} \\
    \end{NiceTabular}
    \caption{Relative speedup of \moodist over NCCL's fastest mode ($t_{\text{NCCL}} / t_{\text{\moodist}}$; $> 1$ implies \moodist is faster). AllReduce (AR), ReduceScatter (RS), and AllGather (AG) primitives are all benchmarked using the configuration in \Cref{tab:setups} with bf16 precision. NCCL's fastest mode is denoted by the superscript: $p$ (plain buffers), $a$ (registered buffers from the process group's allocator), or $s$, symmetric memory.}
    \label{tab:speedup}
\end{table*}

For 64 KiB and 1 MiB message sizes in \Cref{tab:speedup}, a latency floor is visible. For this analysis, we define per-operation overhead as the time a collective takes when no data is sent. In one rack, \moodist is 1.8--5.0x faster than NCCL at 64 KiB--1 MiB, where per-operation overhead dominates; \moodist's AllReduce latency is almost invariant with buffer size at these sizes. In a single-rack setting, the difference in overhead is host-side; in NCCL, it comes largely from \texttt{torch.distributed} and NCCL's own host path. On the GPU alone, NCCL's symmetric memory kernels recover some performance in a single rack. Across racks and over RoCE, \moodist outperforms NCCL on the GPU as well, likely because \moodist exchanges addresses once per operation and signals once per chunk, whereas NCCL handshakes per buffer slot. Across NVLink domains, NCCL requires symmetric memory for small messages to obtain good performance.

AllReduce across domains shows a significant 1.70--4.00x speedup (and for 1 MiB, 57 vs.\ 228~$\mu$s of latency) for two-rack configurations, and up to 3.86x on 256 GPUs. This speedup grows with RoCE only results, up to 4.38x over NCCL, with large differences in bus bandwidth (at 256 MiB: 765 vs.\ 451 GB/s on two racks, 561 vs.\ 259 GB/s on 256 GPUs, and 310 vs.\ 117 GB/s RoCE only). As discussed in \Cref{sec:communication_algorithms}, each domain is reduced only once before GPUs on the same rail exchange one partial sum. Network traffic per GPU in this case is $\frac{1}{32}$ of the tensor on two racks, and about $\frac{1}{8}$ on 256 GPUs. In contrast, with a one-rack configuration, \moodist has parity with NCCL at sizes $\geq$ 64 MiB given that NCCL's symmetric memory mode also uses NVLS. The bus bandwidth of 942 GB/s (one rack, 256 MiB) is above NVLink's per-direction maximum of 900 GB/s, and is only possible with in-switch reduction (NVLS).

For AllGather and ReduceScatter primitives on NVL72 at 64 MiB and above, performance is bandwidth bound. \moodist's speedup over NCCL is 0.91--1.13x in these cases; both libraries reach approximately 700 GB/s in bus bandwidth --- NVLink bandwidth is the limiting factor. For AllGather, the proxy pass discussed in \Cref{sec:communication_algorithms} keeps the network off of the critical path. AllGather performance at larger buffer sizes is at or slightly below NCCL performance. ReduceScatter has no proxy pass in \moodist, but partial results accumulated within NVLink domains keep fabric traffic minimal. Without the proxy pass, as shown in \Cref{tab:ablations}, a two-rack AllGather at 256 MiB buffer size is 3.6x slower.

For RoCE only configurations, \moodist beats NCCL for large buffer sizes for AllGather and ReduceScatter. Effective per-NIC receive rates (counting each remote shard once per node, over the node's four NICs) for AllGather at a 256 MiB buffer size are 94.7 versus 84.8 GB/s, which is approximately 95\% of the line rate per NIC at 800 Gb/s (\Cref{tab:setups}). Both libraries run their NICs near line rate; \moodist's advantage comes from sending fewer bytes over the network, since the proxy pass (\Cref{sec:communication_algorithms}) brings each remote shard into each node once (28 shards per node, versus 31 for a ring), and per-node partial results do the same for ReduceScatter. As discussed in \Cref{sec:data_path}, \moodist's ordered, one-sided reads, with about one reader per source at a time, matter most under contention: without them, a RoCE-only AllToAll of 1 GiB is 1.8x slower, and RDMA writes make a ReduceScatter of 256 MiB 2.1x slower (\Cref{tab:ablations}).

\Cref{tab:latency_modes} shows the impact of using the \moodist allocator or communication pool (which show similar performance) as opposed to PyTorch allocator-managed memory. On 256 GPUs, PyTorch-allocated buffers are 16--22\% slower at 256 MiB buffer size and 4--6\% slower at 64 KiB size. Even with copies, \moodist still outperforms NCCL's best run in about half of the 256-GPU cells.

In \Cref{tab:other_collectives}, AllToAll performance is 0.92--1.41x NCCL's, whereas Broadcast and Reduce are 2.0--3.9x faster at buffer sizes of 1 MiB or less; from 16 MiB, these are root-bound, since the root sends to (or receives from) every other rank. In \Cref{tab:symm_mem}, \moodist is benchmarked against PyTorch's internal NVLink collectives on one rack. \moodist outperforms these for small AllReduce, and is at parity from buffers sized 64 MiB and larger; both \moodist and PyTorch use NVLS. For AllGather primitives with buffers of 64 MiB and larger, \moodist is 1.14--1.33x faster. For ReduceScatter (within one node), \texttt{symm\_mem} is faster at 64 KiB and 1 MiB, while \moodist is 1.37--1.54x faster from 16 MiB.

\subsection{Compilation and FSDP Performance}
\label{sec:compilation_fsdp_perf}

\Cref{tab:compileop} shows the performance of \compileop on primitive workloads that matter. Selected-gather presents a collective in which a tensor is gathered from a combination of devices, but only part of that tensor is needed on the destination device, similar to the algorithm depicted in \Cref{fig:compileop}.

\begin{table}[t]
    \centering
    \small
    \setlength{\tabcolsep}{4pt}
    \begin{NiceTabular}{lcccccccc}
    \CodeBefore
    \rectanglecolor{metabg}{3-6}{7-6}
    \Body
    \toprule
                         &          &             & \multicolumn{3}{c}{Time (ms)}    & \multicolumn{2}{c}{Speedup over} &             \\
    \cmidrule(lr){4-6}\cmidrule(lr){7-8}
    Workload             & Bytes    & GPUs        & DTensor & \texttt{send}/\texttt{recv} & \moodist & DTensor & \texttt{send}/\texttt{recv}            & Compile (s) \\
    \midrule
    Reshard              & 3 GiB    & 32 $\to$ 24 & 4.665   & 0.759     & 0.216    & 21.6    & 3.51                 & 1.28        \\
    2-D mesh change      & 2 GiB    & 32 $\to$ 32 & 2.343   & 0.979     & 0.265    & 8.84    & 3.69                 & 1.45        \\
    Selected-gather      & 2 GiB    & 24 $\to$ 8  & 3.259   & 0.813     & 0.394    & 8.27    & 2.06                 & 1.57        \\
    Model transfer, 70B  & 131 GiB  & 32 $\to$ 32 & 1,641   & 560       & 377      & 4.35    & 1.49                 & 15.0        \\
    Model transfer, 671B & 1,250 GiB & 32 $\to$ 32 & 16,080  & 1,160     & 496      & 32.4    & 2.34                 & 74.2        \\
    \bottomrule
    \end{NiceTabular}
    \caption{Performance of \compileop versus two baselines, NCCL \texttt{send}/\texttt{recv} and PyTorch DTensor, on GB300 NVL72 racks. DTensor uses \texttt{redistribute} for the 2-D mesh change, and \texttt{full\_tensor()} followed by a slice or index for the reshard and the selected-gather operations. For the model transfer, DTensor uses \texttt{full\_tensor()} followed by a broadcast from one trainer, and NCCL \texttt{send}/\texttt{recv} uses \texttt{batch\_isend\_irecv} of exactly the tensor chunks that \compileop moves (strided pieces packed and unpacked). Workloads are (1) Reshard, where a row-sharded tensor is resharded from 32 to 24 GPUs, (2) 2-D mesh change on a $4 \times 8$ mesh, (3) Selected-gather, where 8 GPUs each gather 4 shards of 24 others, and (4, 5) model transfers from 32 FSDP trainer GPUs in one rack to 32 GPUs in another with Llama-3-70B shapes ($4 \times$ TP-8 replicas) and DeepSeek-V3 shapes (EP over 32 GPUs), all in bf16. \textit{Bytes} measures data read from the source devices, \textit{Time} the slowest rank's median latency, and \textit{Compile} \moodist's one-time compile step on the first primitive call.}
    \label{tab:compileop}
\end{table}

Reshard, 2-D mesh change, and Selected-gather performance are 2.1--3.7x faster than the NCCL \texttt{send/recv} equivalents and 8--22x faster than the DTensor equivalents; a single \moodist plan moves every piece of the tensor in place, as described in \Cref{fig:compileop}. Model transfer of a 671B model has a latency of 0.5 s, 32x faster than DTensor (which broadcasts each tensor individually through a single trainer's network link), and is 2.3x faster than NCCL \texttt{send/recv}, and is close to the NIC bandwidth limit for 38 GiB expert shards.

For FSDP2 transfers in \Cref{tab:fsdp2}, FSDP2 is used with \texttt{fully\_shard} called in each layer. NCCL's fastest mode is used with symmetric memory in every row, and \moodist uses its communication pool, which FSDP2 uses through \texttt{set\_allocate\_memory\_from\_process\_group\_for\_comm}. \moodist improves by 1.01--1.08x on the linear model (with the largest speedup on the two-rack configuration) and is at parity with the Llama-like model. In these scenarios, communication overlaps a significant amount of compute.

\begin{table}[t]
    \centering
    \setlength{\tabcolsep}{4pt}
    \begin{NiceTabular}{llcccc}
    \CodeBefore
    \rectanglecolor{metabg}{2-4}{5-4}
    \Body
    \toprule
    Model & Configuration & NCCL (ms) & \moodist (ms) & \moodist, PyTorch alloc.\ (ms) & Speedup \\
    \midrule
    $4 \times$ Linear      & One rack      & 23.0\textsuperscript{s} & 22.8 & 25.0 & 1.01 \\
                           & Two racks     & 24.9\textsuperscript{s} & 23.0 & 25.1 & 1.08 \\
    Llama-3-8B-like        & One rack      & 386\textsuperscript{s}  & 379  & 392  & 1.02 \\
                           & Two racks     & 386\textsuperscript{s}  & 384  & 399  & 1.01 \\
    \bottomrule
    \end{NiceTabular}
    \caption{Results of FSDP benchmarks (using \texttt{fully\_shard} per layer) showing median training step time with \moodist versus NCCL in its fastest mode (see \Cref{tab:speedup}). The $4 \times$ Linear model has four $16384 \times 16384$ linear layers (1.07B parameters in total), 4096 tokens per GPU, and SGD. Llama-3-8B-like is a derived implementation of TorchTitan's \citep{liang2025torchtitan} Llama 3 8B configuration with 8.03B parameters, 8192 tokens per GPU, and AdamW. All benchmarks use bf16 parameters and fp32 gradient reductions; times are medians over 100 (Linear) or 40 (Llama) steps after 10 warm-up steps.}
    \label{tab:fsdp2}
\end{table}

\section{Discussion}
\label{sec:discussion}

\moodist is open source\footnote{\href{https://github.com/facebookresearch/moodist}{\texttt{github.com/facebookresearch/moodist}}} and is usable today, in real workloads. In particular \moodist's model transfer efficiency during RL training has been further demonstrated on large scale workloads including the Code World Model \citep{faircodegenteam2025cwmopenweightsllmresearch}. In this scenario, \moodist was scaled to thousands of devices across numerous rails and ran reliably for thousands of steps of RL training over the course of research and production training runs on a large-scale H100 InfiniBand cluster.

Several design decisions enable \moodist's strong performance. Lower per-operation overhead, as discussed in \Cref{sec:execution_model}, improves small message performance dramatically. Within one rack, this improvement is host-side (8--9 vs.\ 44--90~$\mu$s per call), but on the GPU, NCCL's symmetric memory kernels recover some performance. Across racks and over RoCE, \moodist also outperforms NCCL on the GPU. Hierarchical routing as discussed in \Cref{sec:communication_algorithms} improves AllReduce performance across domains. In large-scale settings where RoCE performance is the primary bottleneck, read scheduling, discussed in \Cref{sec:data_path}, improves pure RDMA performance, but isn't needed for NVLink-bound AllGather/ReduceScatter/AllToAll collectives, where other primitive libraries can be complementary.

\paragraph{Limitations} \moodist remains in active development, and presently lacks several features that are straightforward to implement. Broadcast and Reduce primitives, while not widely used in deep learning workloads, currently have poor performance characteristics at large sizes and are root-bound (\Cref{sec:communication_algorithms}). Further, resharding of strided tensors and integration of resharded copies into \compileop can expand the eligible tensor layouts for compilation. Zero-copy functions in \moodist still require \moodist-managed memory, which can be relaxed with additional design. Heuristics also pick transfer modes in several cases (such as ReduceScatter) which can affect performance. Per-operation overhead, while low, grows with the number of ranks, and NUMA bindings are required, with high variance when processes are not NUMA-bound. While in progress, \moodist's collectives cannot yet be captured in CUDA graphs; TorchTitan captures forward and backward passes by default\footnote{\href{https://github.com/pytorch/torchtitan/blob/fc475e1f87130d592c99ab3d42b7e216748ec310/torchtitan/config/configs.py\#L64}{TorchTitan \texttt{training.disable\_accelerator\_graphs}}}, and in our measurements, NCCL gains approximately 10\% from using CUDA graphs in that configuration.

Future work on \moodist can mitigate many of these, including compile-time measured tuning, GPU-initiated RDMA as implemented in \citet{hamidouche2025gpuinitiatednetworkingnccl} or proxied by the CPU on the GPU's behalf as in UCCL-EP, TMA tensor maps for more efficient copies, NVLS broadcast and tree Broadcast/Reduce algorithm implementations, and a batched copy-engine mode similar to ConCCL.

\section{Conclusion}
\label{sec:conclusion}

We present \moodist, a collective communications library with a CPU-driven, zero-copy, read-driven architecture with JIT-compiled kernels, online topology awareness, and efficient scheduling. \moodist matches or outperforms NCCL on a variety of workloads relevant to large scale neural training, including fully-sharded data-parallel training. Across four GB300 configurations, \moodist's collectives are 1.44--1.98x faster than NCCL's fastest mode by geometric mean, and up to 4.98x faster. \moodist is designed for RoCE and InfiniBand fabrics, and has been used at scale in large training and RL settings to accelerate workloads. \moodist is open source and features a drop-in API for PyTorch as well as general APIs for large-scale communication.

\clearpage
\newpage
\bibliographystyle{assets/plainnat}
\bibliography{paper}

\begin{thebibliography}{57}
\providecommand{\natexlab}[1]{#1}
\providecommand{\url}[1]{\texttt{#1}}
\expandafter\ifx\csname urlstyle\endcsname\relax
  \providecommand{\doi}[1]{doi: #1}\else
  \providecommand{\doi}{doi: \begingroup \urlstyle{rm}\Url}\fi

\bibitem[Agostini et~al.(2018)Agostini, Rossetti, and Potluri]{Agostini_2018}
E.~Agostini, D.~Rossetti, and S.~Potluri.
\newblock {GPUDirect Async: Exploring GPU synchronous communication techniques
  for InfiniBand clusters}.
\newblock \emph{Journal of Parallel and Distributed Computing}, 114:\penalty0
  28–45, April 2018.
\newblock ISSN 0743-7315.
\newblock \doi{10.1016/j.jpdc.2017.12.007}.
\newblock \url{http://dx.doi.org/10.1016/j.jpdc.2017.12.007}.

\bibitem[Agrawal et~al.(2025)Agrawal, Aga, Pati, and Islam]{Agrawal_2025}
Anirudha Agrawal, Shaizeen Aga, Suchita Pati, and Mahzabeen Islam.
\newblock {ConCCL: Optimizing ML Concurrent Computation and Communication with
  GPU DMA Engines}.
\newblock In \emph{2025 IEEE International Symposium on Performance Analysis of
  Systems and Software (ISPASS)}, page 1–11. IEEE, May 2025.
\newblock \doi{10.1109/ispass64960.2025.00018}.
\newblock \url{http://dx.doi.org/10.1109/ISPASS64960.2025.00018}.

\bibitem[Bland et~al.(2026)Bland, Antunes, Huse, Muthu, Abouchaev, Alam,
  Alperen, Andronov, Akkara, Badhwar,
  et~al.]{bland2026hcclcollectivecommunicationmeta}
Wesley Bland, Tiago Antunes, Lars~Paul Huse, Chidambaram Muthu, Adel Abouchaev,
  Rabib Alam, Abdullah Alperen, Alexey Andronov, Jose~Anto Akkara, Vineet
  Badhwar, et~al.
\newblock {HCCL: Collective Communication for Meta Training and Inference
  Accelerators}, 2026.
\newblock \url{https://arxiv.org/abs/2608.00358}.

\bibitem[Brown et~al.(2020)Brown, Mann, Ryder, Subbiah, Kaplan, Dhariwal,
  Neelakantan, Shyam, Sastry, Askell, et~al.]{NEURIPS2020_1457c0d6}
Tom Brown, Benjamin Mann, Nick Ryder, Melanie Subbiah, Jared~D Kaplan, Prafulla
  Dhariwal, Arvind Neelakantan, Pranav Shyam, Girish Sastry, Amanda Askell,
  et~al.
\newblock {Language Models are Few-Shot Learners}.
\newblock In H.~Larochelle, M.~Ranzato, R.~Hadsell, M.F. Balcan, and H.~Lin,
  editors, \emph{Advances in Neural Information Processing Systems}, volume~33,
  pages 1877--1901. Curran Associates, Inc., 2020.
\newblock
  \url{https://proceedings.neurips.cc/paper_files/paper/2020/file/1457c0d6bfcb4967418bfb8ac142f64a-Paper.pdf}.

\bibitem[Cai et~al.(2021)Cai, Liu, Maleki, Musuvathi, Mytkowicz, Nelson, and
  Saarikivi]{Cai_2021}
Zixian Cai, Zhengyang Liu, Saeed Maleki, Madanlal Musuvathi, Todd Mytkowicz,
  Jacob Nelson, and Olli Saarikivi.
\newblock {Synthesizing optimal collective algorithms}.
\newblock In \emph{Proceedings of the 26th ACM SIGPLAN Symposium on Principles
  and Practice of Parallel Programming}, PPoPP ’21, page 62–75. ACM,
  February 2021.
\newblock \doi{10.1145/3437801.3441620}.
\newblock \url{http://dx.doi.org/10.1145/3437801.3441620}.

\bibitem[Chen et~al.(2026)Chen, Yao, and Panda]{Chen_2026}
Chen-Chun Chen, Jinghan Yao, and Dhabaleswar~K. Panda.
\newblock {Design and Implementation of Multi-Rail-Aware Hierarchical MPI
  Reduce-Scatter and Allgather Operations}.
\newblock In \emph{ISC High Performance 2026 Research Paper Proceedings (41st
  International Conference)}, page 1–11. IEEE, June 2026.
\newblock \doi{10.23919/isc.2026.11520482}.
\newblock \url{http://dx.doi.org/10.23919/ISC.2026.11520482}.

\bibitem[Cowan et~al.(2023)Cowan, Maleki, Musuvathi, Saarikivi, and
  Xiong]{Cowan_2023}
Meghan Cowan, Saeed Maleki, Madanlal Musuvathi, Olli Saarikivi, and Yifan
  Xiong.
\newblock {MSCCLang: Microsoft Collective Communication Language}.
\newblock In \emph{Proceedings of the 28th ACM International Conference on
  Architectural Support for Programming Languages and Operating Systems, Volume
  2}, ASPLOS ’23, page 502–514. ACM, January 2023.
\newblock \doi{10.1145/3575693.3575724}.
\newblock \url{http://dx.doi.org/10.1145/3575693.3575724}.

\bibitem[Devlin et~al.(2019)Devlin, Chang, Lee, and
  Toutanova]{devlin-etal-2019-bert}
Jacob Devlin, Ming-Wei Chang, Kenton Lee, and Kristina Toutanova.
\newblock {{BERT}: Pre-training of Deep Bidirectional Transformers for Language
  Understanding}.
\newblock In Jill Burstein, Christy Doran, and Thamar Solorio, editors,
  \emph{Proceedings of the 2019 Conference of the {N}orth {A}merican Chapter of
  the {A}ssociation for {C}omputational {L}inguistics: Human Language
  Technologies, Volume 1 (Long and Short Papers)}, pages 4171--4186,
  Minneapolis, Minnesota, June 2019. Association for Computational Linguistics.
\newblock \doi{10.18653/v1/N19-1423}.
\newblock \url{https://aclanthology.org/N19-1423/}.

\bibitem[{FAIR CodeGen team} et~al.(2025){FAIR CodeGen team}, Copet,
  Carbonneaux, Cohen, Gehring, Kahn, Kossen, Kreuk, McMilin, Meyer,
  et~al.]{faircodegenteam2025cwmopenweightsllmresearch}
{FAIR CodeGen team}, Jade Copet, Quentin Carbonneaux, Gal Cohen, Jonas Gehring,
  Jacob Kahn, Jannik Kossen, Felix Kreuk, Emily McMilin, Michel Meyer, et~al.
\newblock {CWM: An Open-Weights LLM for Research on Code Generation with World
  Models}, 2025.
\newblock \url{https://arxiv.org/abs/2510.02387}.

\bibitem[Fei et~al.(2026)Fei, Zhao, Xu, Fang, Zhu, Xu, Huang, and
  Yu]{fei2026hoccloffloadingcollectivecommunication}
Yao Fei, Gongming Zhao, Hongli Xu, Jin Fang, Jiacheng Zhu, Shuo Xu, Kun Huang,
  and Zhuolong Yu.
\newblock {HOCCL: Offloading Collective Communication from GPU Cores to
  Accelerate Distributed Training}, 2026.
\newblock \url{https://arxiv.org/abs/2609.34334}.

\bibitem[Fernandez et~al.(2025)Fernandez, Wehrstedt, Shamis, Elhoushi, Saladi,
  Bisk, Strubell, and Kahn]{fernandez2025hardwarescalingtrendsdiminishing}
Jared Fernandez, Luca Wehrstedt, Leonid Shamis, Mostafa Elhoushi, Kalyan
  Saladi, Yonatan Bisk, Emma Strubell, and Jacob Kahn.
\newblock {Hardware Scaling Trends and Diminishing Returns in Large-Scale
  Distributed Training}, 2025.
\newblock \url{https://arxiv.org/abs/2411.13055}.

\bibitem[Gangidi et~al.(2024)Gangidi, Miao, Zheng, Bondu, Goes, Morsy, Puri,
  Riftadi, Shetty, Yang, et~al.]{Gangidi_2024}
Adithya Gangidi, Rui Miao, Shengbao Zheng, Sai~Jayesh Bondu, Guilherme Goes,
  Hany Morsy, Rohit Puri, Mohammad Riftadi, Ashmitha~Jeevaraj Shetty, Jingyi
  Yang, et~al.
\newblock {RDMA over Ethernet for Distributed Training at Meta Scale}.
\newblock In \emph{Proceedings of the ACM SIGCOMM 2024 Conference}, ACM SIGCOMM
  ’24, page 57–70. ACM, August 2024.
\newblock \doi{10.1145/3651890.3672233}.
\newblock \url{http://dx.doi.org/10.1145/3651890.3672233}.

\bibitem[Grattafiori et~al.(2024)Grattafiori, Dubey, Jauhri, Pandey, Kadian,
  Al-Dahle, Letman, Mathur, Schelten, Vaughan,
  et~al.]{grattafiori2024llama3herdmodels}
Aaron Grattafiori, Abhimanyu Dubey, Abhinav Jauhri, Abhinav Pandey, Abhishek
  Kadian, Ahmad Al-Dahle, Aiesha Letman, Akhil Mathur, Alan Schelten, Alex
  Vaughan, et~al.
\newblock {The Llama 3 Herd of Models}, 2024.
\newblock \url{https://arxiv.org/abs/2407.21783}.

\bibitem[Guo et~al.(2016)Guo, Wu, Deng, Soni, Ye, Padhye, and
  Lipshteyn]{Guo_2016}
Chuanxiong Guo, Haitao Wu, Zhong Deng, Gaurav Soni, Jianxi Ye, Jitu Padhye, and
  Marina Lipshteyn.
\newblock {RDMA over Commodity Ethernet at Scale}.
\newblock In \emph{Proceedings of the 2016 ACM SIGCOMM Conference}, SIGCOMM
  ’16, page 202–215. ACM, August 2016.
\newblock \doi{10.1145/2934872.2934908}.
\newblock \url{http://dx.doi.org/10.1145/2934872.2934908}.

\bibitem[Hamidouche et~al.(2025)Hamidouche, Bachan, Markthub, Gootzen,
  Agostini, Jeaugey, Shafi, Theodorakis, and
  Venkata]{hamidouche2025gpuinitiatednetworkingnccl}
Khaled Hamidouche, John Bachan, Pak Markthub, Peter-Jan Gootzen, Elena
  Agostini, Sylvain Jeaugey, Aamir Shafi, Georgios Theodorakis, and
  Manjunath~Gorentla Venkata.
\newblock {GPU-Initiated Networking for NCCL}, 2025.
\newblock \url{https://arxiv.org/abs/2511.15076}.

\bibitem[Hoefler et~al.(2025)Hoefler, Schramm, Spada, Underwood, Alexander,
  Alverson, Bottorff, Caulfield, Handley, Huang,
  et~al.]{hoefler2025ultraethernetsdesignprinciples}
Torsten Hoefler, Karen Schramm, Eric Spada, Keith Underwood, Cedell Alexander,
  Bob Alverson, Paul Bottorff, Adrian Caulfield, Mark Handley, Cathy Huang,
  et~al.
\newblock {Ultra Ethernet's Design Principles and Architectural Innovations},
  2025.
\newblock \url{https://arxiv.org/abs/2508.08906}.

\bibitem[Hoffmann et~al.(2022)Hoffmann, Borgeaud, Mensch, Buchatskaya, Cai,
  Rutherford, de~Las~Casas, Hendricks, Welbl, Clark,
  et~al.]{NEURIPS2022_c1e2faff}
Jordan Hoffmann, Sebastian Borgeaud, Arthur Mensch, Elena Buchatskaya, Trevor
  Cai, Eliza Rutherford, Diego de~Las~Casas, Lisa~Anne Hendricks, Johannes
  Welbl, Aidan Clark, et~al.
\newblock {An empirical analysis of compute-optimal large language model
  training}.
\newblock In S.~Koyejo, S.~Mohamed, A.~Agarwal, D.~Belgrave, K.~Cho, and A.~Oh,
  editors, \emph{Advances in Neural Information Processing Systems}, volume~35,
  pages 30016--30030. Curran Associates, Inc., 2022.
\newblock \doi{10.52202/068431-2176}.
\newblock
  \url{https://proceedings.neurips.cc/paper_files/paper/2022/file/c1e2faff6f588870935f114ebe04a3e5-Paper-Conference.pdf}.

\bibitem[Hu et~al.(2025)Hu, Shen, Bonato, Jeaugey, Alexander, Spada, Dinan,
  Hammond, and Hoefler]{Hu_2025}
Zhiyi Hu, Siyuan Shen, Tommaso Bonato, Sylvain Jeaugey, Cedell Alexander, Eric
  Spada, James Dinan, Jeff Hammond, and Torsten Hoefler.
\newblock {Demystifying NCCL: An In-Depth Analysis of GPU Communication
  Protocols and Algorithms}.
\newblock In \emph{2025 IEEE Symposium on High-Performance Interconnects
  (HOTI)}, page 48–59. IEEE, August 2025.
\newblock \doi{10.1109/hoti66940.2025.00024}.
\newblock \url{http://dx.doi.org/10.1109/HOTI66940.2025.00024}.

\bibitem[Hwang et~al.(2026)Hwang, Cheng, Dathathri, Jangda, Maleki, Musuvathi,
  Saarikivi, Shah, Yang, Li, et~al.]{Hwang_2026}
Changho Hwang, Peng Cheng, Roshan Dathathri, Abhinav Jangda, Saeed Maleki,
  Madan Musuvathi, Olli Saarikivi, Aashaka Shah, Ziyue Yang, Binyang Li, et~al.
\newblock {MSCCL++: Rethinking GPU Communication Abstractions for AI
  Inference}.
\newblock In \emph{Proceedings of the 31st ACM International Conference on
  Architectural Support for Programming Languages and Operating Systems, Volume
  2}, page 1201–1215. ACM, March 2026.
\newblock \doi{10.1145/3779212.3790188}.
\newblock \url{http://dx.doi.org/10.1145/3779212.3790188}.

\bibitem[Jeaugey(2025)]{jeaugey2025patnewalgorithmallgather}
Sylvain Jeaugey.
\newblock {PAT: a new algorithm for all-gather and reduce-scatter operations at
  scale}, 2025.
\newblock \url{https://arxiv.org/abs/2506.20252}.

\bibitem[Jiang et~al.(2024)Jiang, Lin, Zhong, Huang, Chen, Zhang, Peng, Li,
  Xie, Nong, et~al.]{295549}
Ziheng Jiang, Haibin Lin, Yinmin Zhong, Qi~Huang, Yangrui Chen, Zhi Zhang,
  Yanghua Peng, Xiang Li, Cong Xie, Shibiao Nong, et~al.
\newblock {{MegaScale}: Scaling Large Language Model Training to More Than
  10,000 {GPUs}}.
\newblock In \emph{21st USENIX Symposium on Networked Systems Design and
  Implementation (NSDI 24)}, pages 745--760, Santa Clara, CA, April 2024.
  USENIX Association.
\newblock ISBN 978-1-939133-39-7.
\newblock
  \url{https://www.usenix.org/conference/nsdi24/presentation/jiang-ziheng}.

\bibitem[Jouppi et~al.(2017)Jouppi, Young, Patil, Patterson, Agrawal, Bajwa,
  Bates, Bhatia, Boden, Borchers, et~al.]{Jouppi_2017}
Norman~P. Jouppi, Cliff Young, Nishant Patil, David Patterson, Gaurav Agrawal,
  Raminder Bajwa, Sarah Bates, Suresh Bhatia, Nan Boden, Al~Borchers, et~al.
\newblock {In-Datacenter Performance Analysis of a Tensor Processing Unit}.
\newblock In \emph{Proceedings of the 44th Annual International Symposium on
  Computer Architecture}, ISCA ’17, page 1–12. ACM, June 2017.
\newblock \doi{10.1145/3079856.3080246}.
\newblock \url{http://dx.doi.org/10.1145/3079856.3080246}.

\bibitem[Kandadi et~al.(2026)Kandadi, Kwon, Potluri, Chu, Wen, Kousha, Lym,
  Nitin, and Venkata]{kandadi2026ncclm2nlayouttopologyaware}
Kaushik Kandadi, Youngeun Kwon, Sreeram Potluri, Ching-Hsiang Chu, Ke~Wen,
  Pouya Kousha, Sangkug Lym, Nitin Nitin, and Manjunath~Gorentla Venkata.
\newblock {NCCL M2N: A Layout- and Topology-Aware Collective for Distributed
  Tensor Resharding}, 2026.
\newblock \url{https://arxiv.org/abs/2610.07516}.

\bibitem[Kaplan et~al.(2020)Kaplan, McCandlish, Henighan, Brown, Chess, Child,
  Gray, Radford, Wu, and Amodei]{kaplan2020scalinglawsneurallanguage}
Jared Kaplan, Sam McCandlish, Tom Henighan, Tom~B. Brown, Benjamin Chess, Rewon
  Child, Scott Gray, Alec Radford, Jeffrey Wu, and Dario Amodei.
\newblock {Scaling Laws for Neural Language Models}, 2020.
\newblock \url{https://arxiv.org/abs/2001.08361}.

\bibitem[Kim et~al.(2024)Kim, Ryu, and Lee]{Kim_2024}
Heehoon Kim, Junyeol Ryu, and Jaejin Lee.
\newblock {TCCL: Discovering Better Communication Paths for PCIe GPU Clusters}.
\newblock In \emph{Proceedings of the 29th ACM International Conference on
  Architectural Support for Programming Languages and Operating Systems, Volume
  3}, ASPLOS ’24, page 999–1015. ACM, April 2024.
\newblock \doi{10.1145/3620666.3651362}.
\newblock \url{http://dx.doi.org/10.1145/3620666.3651362}.

\bibitem[Krizhevsky et~al.(2012)Krizhevsky, Sutskever, and
  Hinton]{NIPS2012_c399862d}
Alex Krizhevsky, Ilya Sutskever, and Geoffrey~E Hinton.
\newblock {ImageNet Classification with Deep Convolutional Neural Networks}.
\newblock In F.~Pereira, C.J. Burges, L.~Bottou, and K.~Weinberger, editors,
  \emph{Advances in Neural Information Processing Systems}, volume~25. Curran
  Associates, Inc., 2012.
\newblock
  \url{https://proceedings.neurips.cc/paper_files/paper/2012/file/c399862d3b9d6b76c8436e924a68c45b-Paper.pdf}.

\bibitem[Li et~al.(2020)Li, Zhao, Varma, Salpekar, Noordhuis, Li, Paszke,
  Smith, Vaughan, Damania, et~al.]{Li_2020}
Shen Li, Yanli Zhao, Rohan Varma, Omkar Salpekar, Pieter Noordhuis, Teng Li,
  Adam Paszke, Jeff Smith, Brian Vaughan, Pritam Damania, et~al.
\newblock {PyTorch distributed: experiences on accelerating data parallel
  training}.
\newblock \emph{Proceedings of the VLDB Endowment}, 13\penalty0 (12):\penalty0
  3005–3018, August 2020.
\newblock ISSN 2150-8097.
\newblock \doi{10.14778/3415478.3415530}.
\newblock \url{http://dx.doi.org/10.14778/3415478.3415530}.

\bibitem[Liang et~al.(2025)Liang, Liu, Wright, Constable, Gu, Huang, Zhang,
  Feng, Huang, Wang, et~al.]{liang2025torchtitan}
Wanchao Liang, Tianyu Liu, Less Wright, Will Constable, Andrew Gu, Chien-Chin
  Huang, Iris Zhang, Wei Feng, Howard Huang, Junjie Wang, et~al.
\newblock {{TorchTitan}: One-stop {PyTorch} native solution for production
  ready {LLM} pretraining}.
\newblock In \emph{International Conference on Learning Representations
  (ICLR)}, 2025.
\newblock \url{https://openreview.net/forum?id=SFN6Wm7YBI}.

\bibitem[Licker et~al.(2026)Licker, Hu, Zaytsev, and
  Chen]{licker2026fabriclibrdmapointtopointcommunication}
Nandor Licker, Kevin Hu, Vladimir Zaytsev, and Lequn Chen.
\newblock {fabric-lib: RDMA Point-to-Point Communication for LLM Systems},
  2026.
\newblock \url{https://arxiv.org/abs/2510.27656}.

\bibitem[Liu et~al.(2024)Liu, Arzani, Kakarla, Zhao, Liu, Castro, Kandula, and
  Marshall]{Liu_2024}
Xuting Liu, Behnaz Arzani, Siva Kesava~Reddy Kakarla, Liangyu Zhao, Vincent
  Liu, Miguel Castro, Srikanth Kandula, and Luke Marshall.
\newblock {Rethinking Machine Learning Collective Communication as a
  Multi-Commodity Flow Problem}.
\newblock In \emph{Proceedings of the ACM SIGCOMM 2024 Conference}, ACM SIGCOMM
  ’24, page 16–37. ACM, August 2024.
\newblock \doi{10.1145/3651890.3672249}.
\newblock \url{http://dx.doi.org/10.1145/3651890.3672249}.

\bibitem[Mao et~al.(2026)Mao, Zhang, Cui, Huang, You, Chen, Xu, Gu, Shenker,
  Raiciu, et~al.]{mao2026ucclepportableexpertparallelcommunication}
Ziming Mao, Yihan Zhang, Chihan Cui, Zhen Huang, Kaichao You, Zhongjie Chen,
  Zhiying Xu, Zhenyu Gu, Scott Shenker, Costin Raiciu, et~al.
\newblock {UCCL-EP: Portable Expert-Parallel Communication}, 2026.
\newblock \url{https://arxiv.org/abs/2512.19849}.

\bibitem[{Message Passing Interface Forum}(2025)]{mpi50}
{Message Passing Interface Forum}.
\newblock \emph{{{MPI}: A Message-Passing Interface Standard Version 5.0}},
  June 2025.
\newblock \url{https://www.mpi-forum.org/docs/mpi-5.0/mpi50-report.pdf}.

\bibitem[Mittal et~al.(2018)Mittal, Shpiner, Panda, Zahavi, Krishnamurthy,
  Ratnasamy, and Shenker]{Mittal_2018}
Radhika Mittal, Alexander Shpiner, Aurojit Panda, Eitan Zahavi, Arvind
  Krishnamurthy, Sylvia Ratnasamy, and Scott Shenker.
\newblock {Revisiting network support for RDMA}.
\newblock In \emph{Proceedings of the 2018 Conference of the ACM Special
  Interest Group on Data Communication}, SIGCOMM ’18, page 313–326. ACM,
  August 2018.
\newblock \doi{10.1145/3230543.3230557}.
\newblock \url{http://dx.doi.org/10.1145/3230543.3230557}.

\bibitem[Nickolls et~al.(2008)Nickolls, Buck, Garland, and
  Skadron]{Nickolls_2008}
John Nickolls, Ian Buck, Michael Garland, and Kevin Skadron.
\newblock {Scalable Parallel Programming with CUDA: Is CUDA the parallel
  programming model that application developers have been waiting for?}
\newblock \emph{Queue}, 6\penalty0 (2):\penalty0 40–53, March 2008.
\newblock ISSN 1542-7749.
\newblock \doi{10.1145/1365490.1365500}.
\newblock \url{http://dx.doi.org/10.1145/1365490.1365500}.

\bibitem[Paszke et~al.(2019)Paszke, Gross, Massa, Lerer, Bradbury, Chanan,
  Killeen, Lin, Gimelshein, Antiga, et~al.]{NEURIPS2019_bdbca288}
Adam Paszke, Sam Gross, Francisco Massa, Adam Lerer, James Bradbury, Gregory
  Chanan, Trevor Killeen, Zeming Lin, Natalia Gimelshein, Luca Antiga, et~al.
\newblock {PyTorch: An Imperative Style, High-Performance Deep Learning
  Library}.
\newblock In H.~Wallach, H.~Larochelle, A.~Beygelzimer, F.~d\textquotesingle
  Alch\'{e}-Buc, E.~Fox, and R.~Garnett, editors, \emph{Advances in Neural
  Information Processing Systems}, volume~32. Curran Associates, Inc., 2019.
\newblock
  \url{https://proceedings.neurips.cc/paper_files/paper/2019/file/bdbca288fee7f92f2bfa9f7012727740-Paper.pdf}.

\bibitem[Pati et~al.(2024)Pati, Aga, Islam, Jayasena, and Sinclair]{Pati_2024}
Suchita Pati, Shaizeen Aga, Mahzabeen Islam, Nuwan Jayasena, and Matthew~D.
  Sinclair.
\newblock {T3: Transparent Tracking \& Triggering for Fine-grained Overlap of
  Compute \& Collectives}.
\newblock In \emph{Proceedings of the 29th ACM International Conference on
  Architectural Support for Programming Languages and Operating Systems, Volume
  2}, ASPLOS ’24, page 1146–1164. ACM, April 2024.
\newblock \doi{10.1145/3620665.3640410}.
\newblock \url{http://dx.doi.org/10.1145/3620665.3640410}.

\bibitem[Qian et~al.(2024)Qian, Xi, Cao, Gao, Xu, Guan, Fu, Shi, Zhu, Miao,
  et~al.]{Qian_2024}
Kun Qian, Yongqing Xi, Jiamin Cao, Jiaqi Gao, Yichi Xu, Yu~Guan, Binzhang Fu,
  Xuemei Shi, Fangbo Zhu, Rui Miao, et~al.
\newblock {Alibaba HPN: A Data Center Network for Large Language Model
  Training}.
\newblock In \emph{Proceedings of the ACM SIGCOMM 2024 Conference}, ACM SIGCOMM
  ’24, page 691–706. ACM, August 2024.
\newblock \doi{10.1145/3651890.3672265}.
\newblock \url{http://dx.doi.org/10.1145/3651890.3672265}.

\bibitem[Qin et~al.(2025)Qin, Li, He, Cui, Ren, Zhang, Wu, Zheng, and
  Xu]{305212}
Ruoyu Qin, Zheming Li, Weiran He, Jialei Cui, Feng Ren, Mingxing Zhang, Yongwei
  Wu, Weimin Zheng, and Xinran Xu.
\newblock {Mooncake: Trading More Storage for Less Computation {\textemdash} A
  {KVCache-centric} Architecture for Serving {LLM} Chatbot}.
\newblock In \emph{23rd USENIX Conference on File and Storage Technologies
  (FAST 25)}, pages 155--170, Santa Clara, CA, February 2025. USENIX
  Association.
\newblock ISBN 978-1-939133-45-8.
\newblock \url{https://www.usenix.org/conference/fast25/presentation/qin}.

\bibitem[Rajbhandari et~al.(2020)Rajbhandari, Rasley, Ruwase, and
  He]{Rajbhandari_2020}
Samyam Rajbhandari, Jeff Rasley, Olatunji Ruwase, and Yuxiong He.
\newblock {ZeRO: Memory Optimizations Toward Training Trillion Parameter
  Models}.
\newblock In \emph{SC20: International Conference for High Performance
  Computing, Networking, Storage and Analysis}, page 1–16. IEEE, November
  2020.
\newblock \doi{10.1109/sc41405.2020.00024}.
\newblock \url{http://dx.doi.org/10.1109/SC41405.2020.00024}.

\bibitem[Recio et~al.(2007)Recio, Metzler, Culley, Hilland, and
  Garcia]{rfc5040}
R.~Recio, B.~Metzler, P.~Culley, J.~Hilland, and D.~Garcia.
\newblock {A Remote Direct Memory Access Protocol Specification}.
\newblock RFC 5040, October 2007.
\newblock \url{https://www.rfc-editor.org/info/rfc5040/}.

\bibitem[Sensi et~al.(2024)Sensi, Bonato, Saam, and Hoefler]{295653}
Daniele~De Sensi, Tommaso Bonato, David Saam, and Torsten Hoefler.
\newblock {Swing: Short-cutting Rings for Higher Bandwidth Allreduce}.
\newblock In \emph{21st USENIX Symposium on Networked Systems Design and
  Implementation (NSDI 24)}, pages 1445--1462, Santa Clara, CA, April 2024.
  USENIX Association.
\newblock ISBN 978-1-939133-39-7.
\newblock \url{https://www.usenix.org/conference/nsdi24/presentation/de-sensi}.

\bibitem[Shah et~al.(2023)Shah, Chidambaram, Cowan, Maleki, Musuvathi,
  Mytkowicz, Nelson, Saarikivi, and Singh]{285084}
Aashaka Shah, Vijay Chidambaram, Meghan Cowan, Saeed Maleki, Madan Musuvathi,
  Todd Mytkowicz, Jacob Nelson, Olli Saarikivi, and Rachee Singh.
\newblock {{TACCL}: Guiding Collective Algorithm Synthesis using Communication
  Sketches}.
\newblock In \emph{20th USENIX Symposium on Networked Systems Design and
  Implementation (NSDI 23)}, pages 593--612, Boston, MA, April 2023. USENIX
  Association.
\newblock ISBN 978-1-939133-33-5.
\newblock \url{https://www.usenix.org/conference/nsdi23/presentation/shah}.

\bibitem[Shalev et~al.(2020)Shalev, Ayoub, Bshara, and Sabbag]{Shalev_2020}
Leah Shalev, Hani Ayoub, Nafea Bshara, and Erez Sabbag.
\newblock {A Cloud-Optimized Transport Protocol for Elastic and Scalable HPC}.
\newblock \emph{IEEE Micro}, 40\penalty0 (6):\penalty0 67–73, November 2020.
\newblock ISSN 1937-4143.
\newblock \doi{10.1109/mm.2020.3016891}.
\newblock \url{http://dx.doi.org/10.1109/MM.2020.3016891}.

\bibitem[Shamis et~al.(2015)Shamis, Venkata, Lopez, Baker, Hernandez, Itigin,
  Dubman, Shainer, Graham, Liss, et~al.]{Shamis_2015}
Pavel Shamis, Manjunath~Gorentla Venkata, M.~Graham Lopez, Matthew~B. Baker,
  Oscar Hernandez, Yossi Itigin, Mike Dubman, Gilad Shainer, Richard~L. Graham,
  Liran Liss, et~al.
\newblock {UCX: An Open Source Framework for HPC Network APIs and Beyond}.
\newblock In \emph{2015 IEEE 23rd Annual Symposium on High-Performance
  Interconnects}, page 40–43. IEEE, August 2015.
\newblock \doi{10.1109/hoti.2015.13}.
\newblock \url{http://dx.doi.org/10.1109/HOTI.2015.13}.

\bibitem[Shoeybi et~al.(2020)Shoeybi, Patwary, Puri, LeGresley, Casper, and
  Catanzaro]{shoeybi2020megatronlmtrainingmultibillionparameter}
Mohammad Shoeybi, Mostofa Patwary, Raul Puri, Patrick LeGresley, Jared Casper,
  and Bryan Catanzaro.
\newblock {Megatron-LM: Training Multi-Billion Parameter Language Models Using
  Model Parallelism}, 2020.
\newblock \url{https://arxiv.org/abs/1909.08053}.

\bibitem[Si et~al.(2026)Si, Balaji, Chen, Chu, Gangidi, Hasan, Iyengar,
  Johnson, Liu, Ren, et~al.]{si2026collectivecommunication100kgpus}
Min Si, Pavan Balaji, Yongzhou Chen, Ching-Hsiang Chu, Adi Gangidi, Saif Hasan,
  Subodh Iyengar, Dan Johnson, Bingzhe Liu, Regina Ren, et~al.
\newblock {Collective Communication for 100k+ GPUs}, 2026.
\newblock \url{https://arxiv.org/abs/2510.20171}.

\bibitem[Sohan et~al.(2026)Sohan, Spada, Davis, Handley, Burstein, Hurson,
  Jose, Kashyap, Pan, Sur, et~al.]{sohan2026multipathreliableconnectionmrc}
Rip Sohan, Eric Spada, Eric Davis, Mark Handley, Idan Burstein, Tony Hurson,
  Jithin Jose, Vivek Kashyap, Rong Pan, Sayantan Sur, et~al.
\newblock {The Multipath Reliable Connection (MRC) Transport}, 2026.
\newblock \url{https://arxiv.org/abs/2606.18170}.

\bibitem[Sul et~al.(2025)Sul, Arora, Spector, and
  Ré]{sul2025parallelkittenssystematicpracticalsimplification}
Stuart~H. Sul, Simran Arora, Benjamin~F. Spector, and Christopher Ré.
\newblock {ParallelKittens: Systematic and Practical Simplification of
  Multi-GPU AI Kernels}, 2025.
\newblock \url{https://arxiv.org/abs/2511.13940}.

\bibitem[Vazhkudai et~al.(2018)Vazhkudai, de~Supinski, Bland, Geist, Sexton,
  Kahle, Zimmer, Atchley, Oral, Maxwell, et~al.]{Vazhkudai_2018}
Sudharshan~S. Vazhkudai, Bronis~R. de~Supinski, Arthur~S. Bland, Al~Geist,
  James Sexton, Jim Kahle, Christopher~J. Zimmer, Scott Atchley, Sarp Oral,
  Don~E. Maxwell, et~al.
\newblock {The Design, Deployment, and Evaluation of the {CORAL} Pre-Exascale
  Systems}.
\newblock In \emph{SC18: International Conference for High Performance
  Computing, Networking, Storage and Analysis}, pages 661--672. IEEE, November
  2018.
\newblock \doi{10.1109/SC.2018.00055}.

\bibitem[Venkata et~al.(2024)Venkata, Petrov, Lebedev, Bureddy, Aderholdt,
  Ladd, Bloch, Dubman, and Shainer]{Venkata_2024}
Manjunath~Gorentla Venkata, Valentine Petrov, Sergey Lebedev, Devendar Bureddy,
  Ferrol Aderholdt, Joshua Ladd, Gil Bloch, Mike Dubman, and Gilad Shainer.
\newblock {Unified Collective Communication (UCC): An Unified Library for CPU,
  GPU, and DPU Collectives}.
\newblock In \emph{2024 IEEE Symposium on High-Performance Interconnects
  (HOTI)}, page 37–46. IEEE, August 2024.
\newblock \doi{10.1109/hoti63208.2024.00018}.
\newblock \url{http://dx.doi.org/10.1109/HOTI63208.2024.00018}.

\bibitem[Wang et~al.(2019)Wang, Venkataraman, Phanishayee, Thelin, Devanur, and
  Stoica]{wang2019blinkfastgenericcollectives}
Guanhua Wang, Shivaram Venkataraman, Amar Phanishayee, Jorgen Thelin, Nikhil
  Devanur, and Ion Stoica.
\newblock {Blink: Fast and Generic Collectives for Distributed ML}, 2019.
\newblock \url{https://arxiv.org/abs/1910.04940}.

\bibitem[Wang et~al.(2024)Wang, Ghobadi, Shakeri, Zhang, and Hasani]{Wang_2024}
Weiyang Wang, Manya Ghobadi, Kayvon Shakeri, Ying Zhang, and Naader Hasani.
\newblock {Rail-only: A Low-Cost High-Performance Network for Training LLMs
  with Trillion Parameters}.
\newblock In \emph{2024 IEEE Symposium on High-Performance Interconnects
  (HOTI)}, page 1–10. IEEE, August 2024.
\newblock \doi{10.1109/hoti63208.2024.00013}.
\newblock \url{http://dx.doi.org/10.1109/HOTI63208.2024.00013}.

\bibitem[Zhang et~al.(2026)Zhang, Hu, Zhang, Chen, Jia, Zhang, Liu, Chen, Jiao,
  Chen, et~al.]{zhang2026efficientreliableobservablecollective}
Mingjun Zhang, Xiaohe Hu, Menghao Zhang, Ziteng Chen, Yanmin Jia, Yan Zhang,
  Da~Liu, Qing Chen, Fangzheng Jiao, Jun Chen, et~al.
\newblock {An Efficient, Reliable and Observable Collective Communication
  Library in Large-scale GPU Training Clusters}, 2026.
\newblock \url{https://arxiv.org/abs/2510.00991}.

\bibitem[Zhao et~al.(2026)Zhao, Maleki, Wang, Wang, Yang, Pourreza, and
  Krishnamurthy]{316760}
Liangyu Zhao, Saeed Maleki, Yuanhong Wang, Zezhou Wang, Ziyue Yang, Hossein
  Pourreza, and Arvind Krishnamurthy.
\newblock {{ForestColl}: {Throughput-Optimal} Collective Communications on
  Heterogeneous Network Fabrics}.
\newblock In \emph{23rd USENIX Symposium on Networked Systems Design and
  Implementation (NSDI 26)}, pages 2067--2093, Renton, WA, May 2026. USENIX
  Association.
\newblock ISBN 978-1-939133-54-0.
\newblock
  \url{https://www.usenix.org/conference/nsdi26/presentation/zhao-liangyu}.

\bibitem[Zhao et~al.(2023)Zhao, Gu, Varma, Luo, Huang, Xu, Wright, Shojanazeri,
  Ott, Shleifer, et~al.]{Zhao_2023}
Yanli Zhao, Andrew Gu, Rohan Varma, Liang Luo, Chien-Chin Huang, Min Xu, Less
  Wright, Hamid Shojanazeri, Myle Ott, Sam Shleifer, et~al.
\newblock {PyTorch FSDP: Experiences on Scaling Fully Sharded Data Parallel}.
\newblock \emph{Proceedings of the VLDB Endowment}, 16\penalty0 (12):\penalty0
  3848–3860, August 2023.
\newblock ISSN 2150-8097.
\newblock \doi{10.14778/3611540.3611569}.
\newblock \url{http://dx.doi.org/10.14778/3611540.3611569}.

\bibitem[Zhou et~al.(2026)Zhou, Chen, Mao, Lao, Yang, Kannan, Zhang, Gao, Zhao,
  Wu, et~al.]{318505}
Yang Zhou, Zhongjie Chen, Ziming Mao, ChonLam Lao, Shuo Yang, Pravein~Govindan
  Kannan, Xizhi Zhang, Jiaqi Gao, Yilong Zhao, Yongji Wu, et~al.
\newblock {{UCCL-Tran}: An Extensible Software Transport Layer for {GPU}
  Networking}.
\newblock In \emph{20th USENIX Symposium on Operating Systems Design and
  Implementation (OSDI 26)}, pages 1143--1166, Seattle, WA, July 2026. USENIX
  Association.
\newblock ISBN 978-1-939133-55-7.
\newblock
  \url{https://www.usenix.org/conference/osdi26/presentation/zhou-yang}.

\bibitem[Zhu et~al.(2015)Zhu, Eran, Firestone, Guo, Lipshteyn, Liron, Padhye,
  Raindel, Yahia, and Zhang]{Zhu_2015}
Yibo Zhu, Haggai Eran, Daniel Firestone, Chuanxiong Guo, Marina Lipshteyn,
  Yehonatan Liron, Jitendra Padhye, Shachar Raindel, Mohamad~Haj Yahia, and
  Ming Zhang.
\newblock {Congestion Control for Large-Scale RDMA Deployments}.
\newblock In \emph{Proceedings of the 2015 ACM Conference on Special Interest
  Group on Data Communication}, SIGCOMM ’15, page 523–536. ACM, August
  2015.
\newblock \doi{10.1145/2785956.2787484}.
\newblock \url{http://dx.doi.org/10.1145/2785956.2787484}.

\end{thebibliography}

\clearpage
\newpage
\beginappendix

\section{Additional results}
\label{sec:appendix_results}

\begin{table}[H]
    \centering
    \begin{NiceTabular}{llcccccc}
    \CodeBefore
    \rectanglecolor{metabg}{3-6}{17-6}
    \Body
    \toprule
                                    &         & \multicolumn{3}{c}{NCCL}          & \multicolumn{3}{c}{\moodist}                  \\
    \cmidrule(lr){3-5}\cmidrule(lr){6-8}
    Collective                      & Size    & plain & registered & symmetric & comm.\ pool & allocator       & PyTorch alloc. \\
    \midrule
    \multirow{5}{*}{AllReduce}      & 64 KiB  & 134 & 150 & 133 & 185 & 185 & 192 \\
                                    & 1 MiB   & 224 & 224 & 224 & 187 & 187 & 196 \\
                                    & 16 MiB  & 939 & 935 & 943 & 242 & 245 & 253 \\
                                    & 64 MiB  & 1,320 & 1,328 & 1,330 & 353 & 349 & 390 \\
                                    & 256 MiB & 2,072 & 2,063 & 2,088 & 954 & 945 & 1,111 \\
    \midrule
    \multirow{5}{*}{ReduceScatter}  & 64 KiB  & 1,322 & 1,322 & 259 & 190 & 189 & 198 \\
                                    & 1 MiB   & 3,074 & 3,070 & 593 & 503 & 506 & 594 \\
                                    & 16 MiB  & 8,271 & 8,267 & 6,079 & 6,722 & 6,716 & 7,994 \\
                                    & 64 MiB  & 24,038 & 25,260 & 23,569 & 23,855 & 23,815 & 29,157 \\
                                    & 256 MiB & 93,893 & 99,064 & 99,048 & 93,321 & 93,289 & 113,412 \\
    \midrule
    \multirow{5}{*}{AllGather}      & 64 KiB  & 1,313 & 1,320 & 404 & 178 & 177 & 188 \\
                                    & 1 MiB   & 3,072 & 3,071 & 1,177 & 537 & 535 & 620 \\
                                    & 16 MiB  & 8,323 & 8,120 & 8,015 & 6,102 & 5,990 & 7,362 \\
                                    & 64 MiB  & 26,014 & 24,492 & 32,542 & 24,272 & 23,942 & 29,303 \\
                                    & 256 MiB & 95,380 & 92,081 & 97,528 & 97,054 & 96,997 & 117,106 \\
    \bottomrule
    \end{NiceTabular}
    \caption{Latency, in microseconds, on 256 GPUs by NCCL buffer mode and by \moodist memory source: the communication pool, \moodist's CUDA allocator (both zero-copy), and PyTorch's CUDA allocator (which \moodist copies through pool buffers).}
    \label{tab:latency_modes}
\end{table}

\begin{table}[H]
    \centering
    \begin{NiceTabular}{lcccccc}
    \toprule
            & \multicolumn{3}{c}{One rack}       & \multicolumn{3}{c}{Two racks}      \\
    \cmidrule(lr){2-4}\cmidrule(lr){5-7}
    Size    & AllToAll & Broadcast & Reduce & AllToAll & Broadcast & Reduce \\
    \midrule
    64 KiB  & 1.41\textsuperscript{s} & 2.83\textsuperscript{a} & 3.88\textsuperscript{s} & 1.30\textsuperscript{s} & 1.98\textsuperscript{s} & 2.59\textsuperscript{s} \\
    1 MiB   & 1.29\textsuperscript{p} & 2.30\textsuperscript{a} & 3.70\textsuperscript{s} & 0.92\textsuperscript{s} & 2.13\textsuperscript{p} & 3.05\textsuperscript{p} \\
    16 MiB  & 1.20\textsuperscript{p} & 0.16\textsuperscript{a} & 0.82\textsuperscript{p} & 1.10\textsuperscript{a} & 0.33\textsuperscript{s} & 1.14\textsuperscript{p} \\
    64 MiB  & 1.10\textsuperscript{a} & 0.04\textsuperscript{a} & 0.27\textsuperscript{s} & 1.07\textsuperscript{p} & 0.12\textsuperscript{a} & 0.54\textsuperscript{a} \\
    256 MiB & 1.03\textsuperscript{a} & 0.04\textsuperscript{a} & 0.25\textsuperscript{s} & 1.16\textsuperscript{p} & 0.06\textsuperscript{p} & 0.30\textsuperscript{p} \\
    \bottomrule
    \end{NiceTabular}
    \caption{Speedup of \moodist over NCCL's fastest mode for additional collectives, similarly to \Cref{tab:speedup}.}
    \label{tab:other_collectives}
\end{table}

\begin{table}[H]
    \centering
    \setlength{\tabcolsep}{3pt}
    \begin{NiceTabular}{lllccc}
    \toprule
    Mechanism                  & Workload               & Configuration                & On (ms) & Off (ms) & Off / On \\
    \midrule
    Proxy pass                 & AllGather, 256 MiB     & Two racks                    & 25.3    & 90.8     & 3.6      \\
    One RDMA reader per source & AllToAll, 1 GiB        & RoCE only                    & 9.99    & 18.1     & 1.8      \\
    RDMA reads (vs.\ writes)   & ReduceScatter, 256 MiB & RoCE only, $16 \times 4$     & 43.4    & 89.7     & 2.1      \\
    Ring of domains            & ReduceScatter, 64 MiB  & RoCE only, $16 \times 4$     & 10.9    & 12.3     & 1.1      \\
    NVLS                       & AllReduce, 256 MiB     & One rack                     & 0.550   & 0.842    & 1.5      \\
    Two rounds                 & AllReduce, 64 MiB      & RoCE only, $16 \times 4$     & 0.571   & 3.94     & 6.9      \\
    \bottomrule
    \end{NiceTabular}
    \caption{Design ablations, where configurable mechanisms are removed from \moodist via configuration. The number of RDMA readers per source has no configuration option, in which case off emulates a random read order implementation (8 MiB parts with 2 transferring at a time per NIC). RoCE only, $16 \times 4$ uses 16 nodes of 4 GB300 GPUs per node, with the NVLink fabric disabled.}
    \label{tab:ablations}
\end{table}

\begin{table}[H]
    \centering
    \begin{NiceTabular}{lcccccc}
    \toprule
            & \multicolumn{2}{c}{AllReduce}         & \multicolumn{2}{c}{ReduceScatter}     & \multicolumn{2}{c}{AllGather}         \\
    \cmidrule(lr){2-3}\cmidrule(lr){4-5}\cmidrule(lr){6-7}
    Size    & \texttt{symm\_mem} & \moodist & \texttt{symm\_mem} & \moodist & \texttt{symm\_mem} & \moodist \\
    \midrule
    64 KiB  & 47.9               & 39.0     & 32.7               & 41.9     & 32.9               & 20.3     \\
    1 MiB   & 47.1               & 43.5     & 33.0               & 42.9     & 61.2               & 61.6     \\
    16 MiB  & 51.2               & 49.1     & 123                & 90.0     & 762                & 785      \\
    64 MiB  & 152                & 151      & 486                & 317      & 3,532              & 3,098    \\
    256 MiB & 553                & 552      & 1,895              & 1,228    & 16,531             & 12,394   \\
    \bottomrule
    \end{NiceTabular}
    \caption{Latency in a one-rack GB300 setup, in microseconds, of \moodist versus PyTorch's symmetric memory collectives that do not use NCCL (and use \texttt{torch.ops.symm\_mem}) across AllReduce (the fastest of \texttt{one\_shot\_all\_reduce}, \texttt{two\_shot\_all\_reduce\_}, and \texttt{multimem\_all\_reduce\_}), ReduceScatter (\texttt{reduce\_scatter\_out}, which runs only within one node, so both ReduceScatter columns use 4 GPUs), and AllGather (\texttt{multimem\_all\_gather\_out}). The \texttt{symm\_mem} ops are called directly; \moodist goes through \texttt{torch.distributed}, and its AllReduce and AllGather columns are the one-rack runs of \Cref{tab:speedup}.}
    \label{tab:symm_mem}
\end{table}

\end{document}